\documentclass[10pt,twocolumn,letterpaper]{article}
\usepackage[pagenumbers]{cvpr}
\usepackage{fontspec}
\usepackage{xcolor,array,longtable,multirow,colortbl}
\definecolor{oursrow}{RGB}{237,240,250}
\makeatletter
\newcommand{\oursrow}{\rlap{\smash{\textcolor{oursrow}{\rule[-\dp\@arstrutbox]{\linewidth}{\dimexpr\ht\@arstrutbox+\dp\@arstrutbox\relax}}}}}
\makeatother

\usepackage{amsmath,amssymb,graphicx,booktabs,multicol,needspace}
\usepackage{lineno}
\usepackage{algorithm,algpseudocode}
\definecolor{cvprblue}{rgb}{0.21,0.49,0.74}
\definecolor{scoreblue}{HTML}{2274AA}
\newcommand{\scoreunc}[1]{\,{\normalfont\scriptsize\textcolor{scoreblue}{$\pm\,#1$}}}
\newcommand{\scoreplain}[1]{#1\phantom{\scoreunc{0.00}}}
\usepackage[pagebackref,breaklinks,colorlinks,allcolors=cvprblue]{hyperref}
\def\confName{CVPR}
\def\confYear{2027}
\newcommand{\datasetname}{AirViewCars}
\DeclareMathOperator*{\argmax}{arg\,max}
\title{\datasetname: Aerial Views for Active Fine-Grained Vehicle Recognition}

\author{
Lan Luo$^{1}$, Haojia Wei$^{2}$, Jue Chen$^{1}$,
Ziqi Ye$^{3}$,\\
Xue Jiang$^{4}$, Zhihang Zhong$^{4}$, Yue Zhou*$^{1}$\\[0.4em]
$^{1}$East China Normal University \quad
$^{2}$University of California, Los Angeles\\
$^{3}$Fudan University \quad
$^{4}$Shanghai Jiao Tong University
}

\DeclareMathSizes{9}{9}{7}{7}
\begin{document}
\maketitle
\begin{abstract}
Fine-grained vehicle recognition has largely been studied from ground-level views, while vision systems for future three-dimensional traffic will need to recognize vehicles from a wider range of viewpoints. From the air, the visible parts, projected shape, and scale of fine details change, so cues that distinguish models on the ground may no longer be reliable. To study this shift, we introduce \datasetname, a multi-view dataset of parked ground vehicles photographed by a drone at varying elevation angles and flight altitudes. It provides vehicle crops with brand and model labels and links views of the same car to vehicle-relative camera positions. Spatial maps of recognition accuracy show that informative viewing regions can differ even between models of the same brand. This motivates a reinforcement learning framework for active recognition on recorded views. In replay, a shared recognizer combines the acquired images, and a policy uses its predictions and the supplied camera positions to select a viewpoint before its image is revealed. We evaluate accuracy as a function of view count and estimated acquisition time, including travel and capture. Learned selection improves accuracy over random acquisition, especially when only a few views are available. Brand-specific adaptation further improves recognition as observations accumulate. The dataset, analysis, and framework provide a basis for studying how drones can gather discriminative aerial evidence within a limited observation budget.
\end{abstract}

\section{Introduction}
\label{sec:intro}

If future vehicles can travel in three dimensions, will vision systems still recognize their brand and model from unfamiliar viewpoints? We study one part of this question today by moving the observer into the air. A drone that sees a ground vehicle can take another photograph if the first leaves its model uncertain. With a limited observation budget, which camera position should it choose next?

\begin{figure*}[!t]
\centering
\includegraphics[width=\textwidth]{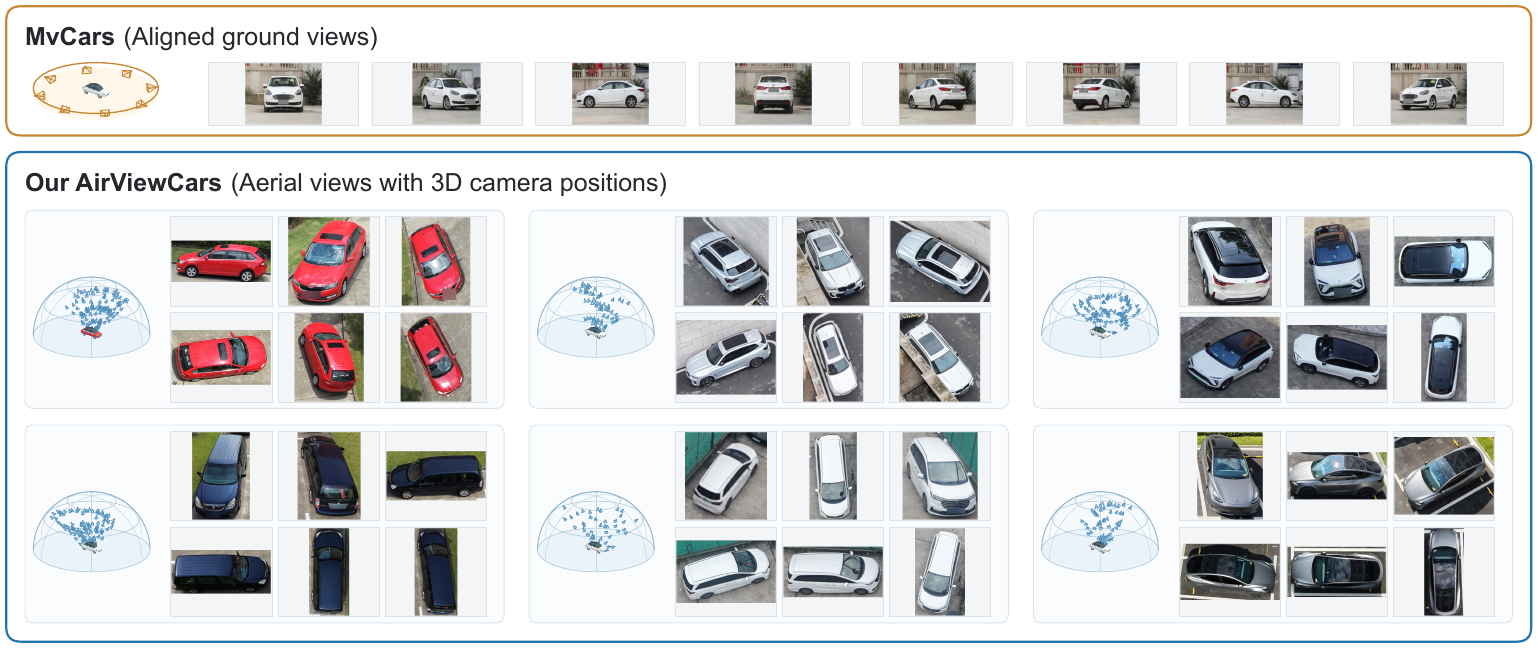}
\caption{\textbf{Ground and aerial multi-view vehicle data.} MvCars~\cite{mafr} provides aligned ground views. \datasetname{} links aerial crops to camera positions spanning azimuth, elevation, and range. Each aerial group shows one car, its recorded camera positions, and six example crops, illustrating both viewpoint variation and vehicle diversity.}
\label{fig:overview}
\end{figure*}

From the ground, the shape of a headlamp or grille may be enough to tell two models apart. From above, those features can become small or disappear, even as the roofline and body proportions come into view. The difficulty also changes with distance: the same side of a car offers different evidence at close range and from farther away. A comparison with CompCars~\cite{compcars} bears out the gap in practice. On shared model names, both tested vision-language models are much less accurate on aerial crops than on ground photographs of the same vehicle models.

An observer that can move has a way to resolve some of this ambiguity. Work on multi-view active fine-grained visual recognition (MAFR)~\cite{mafr} studies this choice with a fixed set of aligned directions around each car. In the air, however, two camera positions in nearly the same direction can differ considerably in range, and the available positions vary from car to car. In \datasetname{}, each car comes with a different set of recorded camera positions in its own frame (Figure~\ref{fig:overview}). Replay starts with these coordinates and one crop, and each subsequent image is revealed only after the observer has chosen the camera position to visit next.

What do those positions reveal? Near-overhead views can help identify one model and offer little evidence for another, even within a brand. A good view on its own can also repeat evidence already in hand. Comparing alternatives after the same first image shows that the benefit of changing elevation varies by model.

Choosing the next view therefore calls for both the geometry of the available viewpoints and an estimate of which models remain plausible. We train a policy to find useful sequences and to rank alternatives at the same step. When the acquired views point to a brand, a specialist can focus on the distinctions among its models.

We summarize our contributions to aerial active vehicle recognition as follows:
\begin{enumerate}
\setlength{\itemsep}{0pt}
\item \textbf{The \datasetname{} dataset.} It contains real drone views of 315 vehicle models at different elevation angles and flight altitudes. Each crop carries brand and model labels and is linked to a physical vehicle and a camera position in its coordinate frame. These links support fine-grained recognition and active view selection when the target is a new vehicle of a known model.
\item \textbf{An analysis of informative viewing regions.} We map model accuracy by viewing position and compare candidate second views after a common first image. The analysis reveals viewing preferences that differ even within a brand and shows how the starting observation affects the value of subsequent views.
\item \textbf{An active recognition framework.} A shared recognizer fuses the acquired images, and a reinforcement learning policy uses the current model probabilities and the geometry of past and candidate views to choose the next observation. We evaluate model accuracy by image count and estimated acquisition time, including travel and capture.
\end{enumerate}

\section{Related work}

\textbf{Fine-grained recognition across views.}
Stanford Cars and CompCars established fine-grained recognition of car models from photographs~\cite{stanfordcars,compcars}. Bilinear features capture local feature interactions, while region selection and learning at multiple scales help isolate subtle cues~\cite{bcnn,ntsnet,transfg,pmg}. In an aerial image, a distinguishing part may be too small to resolve or hidden from the camera. To study what a second view adds, we need to follow the same car. BoxCars116k combines fine labels with roadside tracks and uses 3D boxes to normalize appearance~\cite{boxcars116k}. Roadside VeRi and aerial VRAI use instance links to retrieve the same car~\cite{veri,vrai}. Our task uses these links to accumulate evidence about a model and tests the resulting prediction on new cars.

\textbf{Geometry for aerial acquisition.}
Aerial datasets address localization, tracking, and finer vehicle categories~\cite{dota,uavdt,dfgovd}. MAVREC aligns air and ground observations at the scene level, while AirSpatial pairs views to transfer fine-grained model labels and ground them in aerial scenes~\cite{mavrec,airspatial}. Choosing a new observation also requires linking the target to the camera positions from which it can be seen. Reconstruction datasets offer this complementary geometry~\cite{mvimgnet,sky2ground}. In particular, 3DRealCar links real views of each car to metric camera poses for view synthesis~\cite{realcar}. \datasetname{} links each car's model-labeled views to aerial camera centers, so we can evaluate how recognition changes as the observer moves (Table~\ref{tab:data_context}).

\textbf{Active view selection.}
Multi-view pooling and joint recognition of category and pose use a given collection of images~\cite{mvcnn,gvcnn,rotationnet}. MVSelect chooses which available camera feeds to process under a compute budget~\cite{mvselect}. In active vision, the system chooses how to acquire evidence~\cite{activevision}. The choice can reduce uncertainty about a class or explore a scene for later tasks~\cite{lookahead,lookaround}. Prior methods optimize recognition under a path budget, select views for shape recognition, or seek geometric coverage for reconstruction~\cite{johns2016,veram,gennbv,coverageview}. MAFR is closest in task, evaluating active fine-grained recognition on eight aligned views of real cars~\cite{mafr}. Here we study selection among the positions actually recorded for each car, which vary in azimuth, elevation, and range. Our policy compares these positions using the evidence already acquired; even views from the same direction can reveal different levels of detail.

\section{The \datasetname{} dataset}
\label{sec:dataset}

\begin{table*}[!t]
\centering\small\setlength{\tabcolsep}{3pt}\renewcommand{\arraystretch}{1.12}
\caption{\textbf{Vehicle datasets for aerial active recognition.} Multi-view links images of the same vehicle. Metric geometry specifies 3D locations in real-world units; active recognition evaluates sequential view selection.}
\label{tab:data_context}
\newcommand{\datayes}{$\checkmark$}
\newcommand{\datano}{\textcolor[gray]{0.55}{$\times$}}
\begin{tabular*}{\textwidth}{@{\extracolsep{\fill}}lllcccc@{}}\toprule
\raisebox{4.5pt}{Dataset} & \raisebox{4.5pt}{Venue} & \raisebox{4.5pt}{Viewpoint} & \raisebox{4.5pt}{Labels} & \raisebox{4.5pt}{Multi-view} & \shortstack{Metric\\geometry} & \shortstack{Active\\recognition} \\
\midrule
CompCars (web)~\cite{compcars} & CVPR 2015 & Ground & 1,716 models & \datano & \datano & \datano \\
BoxCars116k~\cite{boxcars116k} & T-ITS 2019 & Ground & 693 fine classes & \datayes & \datano & \datano \\
MvCars~\cite{mafr} & ICCV 2023 & Ground & 233 models & \datayes & \datano & \datayes \\
3DRealCar~\cite{realcar} & ICCV 2025 & Ground & Brands, parts & \datayes & \datayes & \datano \\
\addlinespace[2pt]
VRAI~\cite{vrai} & ICCV 2019 & Air & Vehicle IDs & \datayes & \datano & \datano \\
DFGOVD~\cite{dfgovd} & T-GRS 2026 & Air & 53 types & \datano & \datano & \datano \\
\midrule
\oursrow \textbf{\datasetname{} (Ours)} & --- & \textbf{Air} & \textbf{315 models} & \datayes & \datayes & \datayes \\
\bottomrule\end{tabular*}
\end{table*}

\begin{figure*}[!t]
\centering
\includegraphics[width=.85\textwidth]{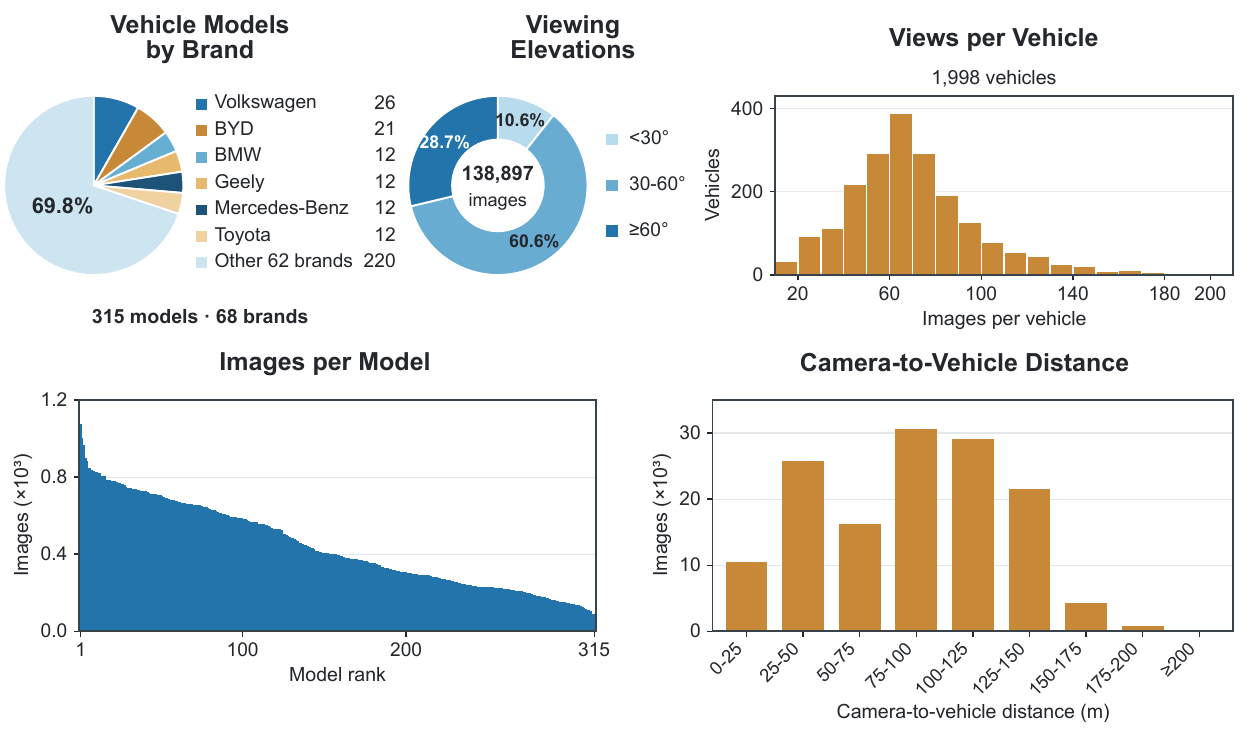}
\caption{\textbf{Dataset composition and spatial coverage.} Distributions of models by brand, images by elevation, views per vehicle, images per model (ranked by frequency), and camera-to-vehicle distance in the evaluation subset.}
\label{fig:gallery}
\end{figure*}

We built \datasetname{} to study aerial model recognition from different camera positions. Model labels, linked views of each car, and metric camera positions support active recognition (Table~\ref{tab:data_context}). Figure~\ref{fig:overview} illustrates the variety of vehicles and observations; Figure~\ref{fig:gallery} summarizes the distributions of models, images, and camera positions.

\subsection{Collection and annotation}

During capture, a car stays parked while a DJI Mini 5 Pro photographs it from different directions, heights, and distances. Target crops use the axis-aligned envelope of the oriented box, padded to a square. Confirmed visible plates are blurred with a Gaussian filter. We retain difficult views when the target remains usable for recognition. Each car has one brand and one model label shared by all its views.

\subsection{Vehicle-relative viewpoints}

A view from the left should have the same meaning whichever way the car is parked. We reconstruct camera centers with COLMAP~\cite{colmap} and align each capture project to the drone's position and altitude measurements. For each view, we project a vehicle anchor to the local ground plane and express the camera offset along the car's forward, left, and up axes. All views of a car share one heading.

In this frame, azimuth $\theta_i$ is zero toward the front. With elevation $\phi_i$ and straight-line range $r_i$, the camera center is
\begin{equation}
\mathbf c_i=r_i[\cos\phi_i\cos\theta_i,\cos\phi_i\sin\theta_i,\sin\phi_i]^\top.
\label{eq:geometry}
\end{equation}
We retain the camera centers in project coordinates to estimate travel between views.

\subsection{Dataset splits and coverage}

The evaluation subset contains 138,897 crops from 1,998 vehicles, covering 315 models and 68 brands (full inventory in Supplementary Sec.~\ref{sec:inventory}). Each car has 16 to 201 views, with a median of 66. Figure~\ref{fig:gallery} shows broad coverage of elevations and ranges, alongside variation in views per car and images per model. About three fifths of the cars cover all eight azimuth sectors and all three elevation bands when counted separately. This coverage lets us compare recognition across viewing regions, while the positions available within each region vary from car to car.

We use the physical car as the unit of the split, keeping all its target-centered crops together. Each model has three to ten cars, with at least one in each split. Balancing image counts and distributions of azimuth, elevation, and range gives the splits comparable viewing coverage within a model. The resulting task evaluates recognition on new cars of known models across these observation conditions. The full collection retains the long tail of vehicle frequencies.

\subsection{Active recognition task}
\label{sec:task}

For each car, \datasetname{} supplies a pool $\{(I_i,\mathbf c_i)\}_{i\in\mathcal V}$ of recorded images and camera centers. Replay begins with one crop and the full pool of vehicle-relative positions. After $k$ acquisitions it has the observed images $H_k$, the visited indices $G_k$, and the remaining indices $U_k=\mathcal V\setminus G_k$. It commits to an index in $U_k$ before its corresponding image is revealed and makes a model prediction from the updated set. Each car's candidate pool defines its available actions.

Common starting images let us compare acquisition rules with the same target and initial evidence. The recorded positions specify each car's available observations and allow us to estimate travel between acquisitions. The dataset supports spatial analysis and sequential evaluation: where useful evidence is found, how well a system recognizes the car from a given number of views, and how much evidence it acquires within an estimated acquisition time budget.

\section{Viewpoint analysis}
\label{sec:analysis}

\subsection{Recognition from the ground and air}
\label{sec:domain-gap}

How much of the recognition ability seen on ground images carries over to aerial crops? CompCars~\cite{compcars} and \datasetname{} share 91 model names, which lets us compare open naming on the same vocabulary. Each multimodal large language model (MLLM) answers the same naming query on ground images and eligible aerial crops of the matched test cars. We weight model names equally (Table~\ref{tab:ground-air}).

\begin{center}
\small\setlength{\tabcolsep}{2.8pt}
\newcommand{\airdrop}[2]{#1\textsubscript{\textcolor[rgb]{0.0,0.5,0.25}{\(\downarrow\!#2\)}}}
\captionof{table}{\textbf{Ground-to-air recognition.} Green subscripts show the accuracy drop from Ground to Air in percentage points.}
\label{tab:ground-air}
\begin{tabular*}{\linewidth}{@{\extracolsep{\fill}}lrrrr@{}}
\toprule
\multirow{2}{*}{MLLM} & \multicolumn{2}{c}{Model (\%)} & \multicolumn{2}{c}{Brand (\%)} \\
\cmidrule(lr){2-3}\cmidrule(l){4-5}
 & \multicolumn{1}{c}{Ground} & \multicolumn{1}{c}{Air} & \multicolumn{1}{c}{Ground} & \multicolumn{1}{c}{Air} \\
\midrule
Qwen3.5-9B & 58.56 & \airdrop{10.06}{48.50} & 93.88 & \airdrop{32.64}{61.24} \\
GPT-6.1-Sol & 78.80 & \airdrop{13.16}{65.64} & 98.37 & \airdrop{28.52}{69.85} \\
\bottomrule
\end{tabular*}
\end{center}

Both models are much less accurate on aerial crops, even at the brand level. This gap motivates studying which aerial observations provide useful evidence. We examine this question through the same-car links in \datasetname{}, comparing views within each target's observation pool.

\begin{figure}[t]
\centering
\includegraphics[width=\linewidth]{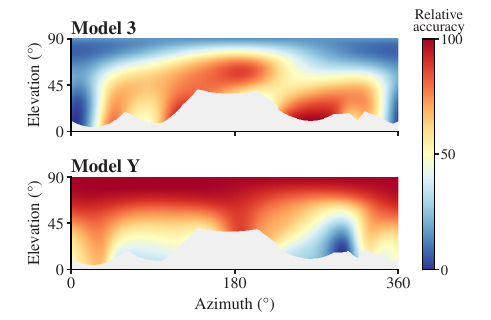}
\caption{\textbf{Different models benefit from different viewpoints.} Range-pooled single-image accuracy is scaled independently to 0--100 within each model on the shared angular support, with equal weight for the two test vehicles. Gray marks unsupported regions. Azimuth starts at the car's front; elevation increases upward.}
\label{fig:mainviewmaps}
\end{figure}

\subsection{Which positions help on their own?}

If similar models were easy to recognize from the same region, that region would be a natural place to look. To test this, we apply the fixed metric-ridge recognizer (Sec.~\ref{sec:reader}) to each test crop on its own and map its relative accuracy across camera positions. In Figure~\ref{fig:mainviewmaps}, near-overhead views are among the most informative for Model Y but among the least informative for Model 3, even on their shared angular support. Our comparison of viewing-region rankings across 108 models also shows little agreement within brands. A brand estimate narrows the recognition problem, but view selection still depends on which models remain plausible.

\subsection{What does a second position add?}

Once a first image is in hand, the single-view rankings tell only part of the story. A view can be informative on its own yet repeat evidence the system already has. To see how much a change in viewing position adds, we fix the car, the first image, and the recognizer. We then match two possible second views in azimuth and range, choosing one near the first view in elevation and one farther from it.

Across 2,093 matched starts, either second view improves recognition by at least seven points. The larger elevation change adds 1.3 points on average, with gains for some models and losses for others. Angular separation alone thus gives an incomplete account of the added evidence. We use the candidate's spatial position, its relation to the observed positions, and the current model prediction to guide acquisition. Section~\ref{sec:spatial-results} examines useful bands for a given start.

\section{Method}
\label{sec:method}

\begin{algorithm}[t]
\caption{Inference with brand routing}
\label{alg:active-recognition}
\small
\noindent\textbf{Input:} First crop $I_{i_1}$; camera centers $\{\mathbf c_i\}_{i\in\mathcal V}$ in the vehicle frame; image budget $K\leq\min(K_{\max},|\mathcal V|)$.\par
\noindent\textbf{Fixed models:} DINOv3/metric-ridge recognizer $\mathcal R$; global policy $\psi_g$ and brand specialists $\{\psi_b\}$ trained with proximal policy optimization (PPO) and pairwise ranking.\par
\noindent\textbf{Output:} Predicted model $\hat y$ and acquired images $H_K$.\par
\smallskip
\begin{algorithmic}[1]
\State Encode range and direction $\{\mathbf x_i\}$ using Eq.~\ref{eq:pose-embedding}
\State $H_1\gets\{I_{i_1}\},\quad G_1\gets\{i_1\}$
\State $\mathbf p_1\gets\mathcal R(H_1)$ \Comment{model probabilities}
\For{$k=1,\ldots,K-1$}
    \State $\hat b_k\gets\argmax_b\sum_{c\in\mathcal C_b}p_k(c)$
    \State $\psi_k\gets\psi_g$ \Comment{global policy}
    \If{specialist $\psi_{\hat b_k}$ is available}
        \State $\psi_k\gets\psi_{\hat b_k}$ \Comment{brand policy}
    \EndIf
    \State $U_k\gets\mathcal V\setminus G_k$ \Comment{remaining positions}
    \State $e_i\gets E(\mathbf x_i)$ for $i\in\mathcal V$
    \State $h_k\gets\operatorname{mean}_{j\in G_k}e_j$ \Comment{visited positions}
    \State $u_k\gets\operatorname{mean}_{j\in U_k}e_j$ \Comment{available positions}
    \For{$i\in U_k$}
        \State $g_{i,k}\gets\operatorname{mean}_{j\in G_k}$
        \Statex\hspace{\algorithmicindent}\hspace{\algorithmicindent}\hspace{\algorithmicindent}$\Phi([\mathbf x_i-\mathbf x_j,\ \mathbf d_i^\top\mathbf d_j])$
        \State $s_{i,k}\gets S([e_i,h_k,u_k,g_{i,k},Q(\mathbf p_k),k/K_{\max}])$
    \EndFor
    \State $i^\star\gets\argmax_{i\in U_k}s_{i,k}$
    \State Acquire $I_{i^\star}$ at camera position $\mathbf c_{i^\star}$
    \State $H_{k+1}\gets H_k\cup\{I_{i^\star}\}$
    \State $G_{k+1}\gets G_k\cup\{i^\star\}$
    \State $\mathbf p_{k+1}\gets\mathcal R(H_{k+1})$ \Comment{updated evidence}
\EndFor
\State \Return $\hat y=\argmax_c p_K(c),\ H_K$
\end{algorithmic}
\smallskip
\noindent $\mathcal C_b$ contains the models of brand $b$; $K_{\max}$ is the training horizon.
The selected policy $\psi_k$ supplies $E,\Phi,Q,S$ (position, relation, probability, and scoring networks).
\end{algorithm}

Our framework estimates a camera position's value before seeing its crop, using candidate geometry and the model evidence acquired so far (Algorithm~\ref{alg:active-recognition}). We share the scorer across positions to handle different candidate layouts and adapt the global policy to individual brands to select views that help distinguish their models.

\subsection{Multi-view recognition}
\label{sec:reader}

Our recognizer $\mathcal R$ combines the set $H_k$ of the first $k$ images. A frozen DINOv3 encoder~\cite{dinov3} extracts a feature $\mathbf f_i$ from each image $I_i$. The mean $\bar{\mathbf f}_k$ gives an order-invariant set representation~\cite{deepsets}. A metric $T$ downweights directions in which cars of the same model tend to differ. With $\mathcal N$ denoting $L_2$ normalization, the set representation $\mathbf z_k$ and model probabilities $\mathbf p_k$ are
\begin{equation}
\begin{aligned}
\bar{\mathbf f}_k&=k^{-1}\!\sum_{I_i\in H_k}\mathbf f_i,\qquad
\mathbf z_k=\mathcal N\bigl(T\mathcal N(\bar{\mathbf f}_k)\bigr),\\
\mathbf p_k&=\operatorname{softmax}\bigl((W^\top\mathbf z_k+\mathbf b)/\tau\bigr).
\end{aligned}
\label{eq:reader}
\end{equation}
Here $W$ and $\mathbf b$ are the weights and bias of the ridge classifier~\cite{ridge}, and $\tau$ is a calibration temperature~\cite{temperature}. We pass the full vector to the policy so that it can track plausible alternatives even when the leading prediction stays the same.

\subsection{Viewpoint scoring}

Before the next image arrives, the system can judge candidate $i$ by its camera center $\mathbf c_i$. Its direction $\mathbf d_i=\mathbf c_i/r_i$ describes the side and elevation from which the car would be seen. Its range $r_i=\lVert\mathbf c_i\rVert_2$ gives an indication of the scale at which details would appear. We represent the position by
\begin{equation}
\mathbf x_i = [\, (\log r_i-\mu_r)/s_r,\ \mathbf d_i^\top \,]^\top,
\qquad e_i=E(\mathbf x_i).
\label{eq:pose-embedding}
\end{equation}
The log-range center $\mu_r$ and scale $s_r$ come from the training cars. The same position encoder $E$ gives an embedding $e_i$ for every candidate.

To assess what a candidate could add, we compare its position with those already visited. For each visited position $j\in G_k$, the relation encoder $\Phi$ maps the descriptor difference and the directional similarity $\mathbf d_i^\top\mathbf d_j$ to an embedding. The average of these relation embeddings, $g_{i,k}$, describes how candidate $i$ compares with the observed views. Meanwhile, $h_k$ and $u_k$ average the position embeddings of the visited and remaining sets, summarizing the observed and available positions. For each remaining position $i\in U_k$, the score $s_{i,k}$ is
\begin{equation}
s_{i,k}=S([e_i,h_k,u_k,g_{i,k},Q(\mathbf p_k),k/K_{\max}]).
\label{eq:score}
\end{equation}
Here $S$ is the shared scoring network, $Q$ encodes the probabilities, and $k/K_{\max}$ measures progress relative to the training horizon $K_{\max}=16$. The pooled summaries and shared scorer associate scores with physical positions independently of list order. The policy can thus compare candidates across different view counts and layouts.

\subsection{Training}
\label{sec:training}

Our training server has two NVIDIA A100 PCIe GPUs with 40 GB of memory each. Training follows three stages: we fit the recognizer, learn a global policy from its feedback across all brands, and then adapt that policy to individual brands. To fit the recognizer, we keep the encoder frozen~\cite{decoupling} and use random prefixes of one to 16 images. The metric comes from within-model variation, and ridge regression weights models equally and balances cars within each model.

For policy training, we fit the same recognizer with fixed regularization. For models with multiple training cars, each car receives feedback from a fit that excludes its fold. For the 71 models with one training car, we use the full training fit. In Eq.~\ref{eq:score}, the feedback probabilities $\tilde{\mathbf p}_k$ replace $\mathbf p_k$ during training. The global policy samples a position according to its scores and learns from the revealed crop using proximal policy optimization (PPO)~\cite{ppo}. Let $y$ be the true model and $\tilde p_{k+1}(c)$ the feedback probability of class $c$ after acquiring image $k+1$. The reward is
\begin{equation}
R_{k+1}=\frac{\mathbf 1[\argmax_c\tilde p_{k+1}(c)=y]}{K_{\max}-1}.
\label{eq:reward}
\end{equation}
The indicator $\mathbf 1[\cdot]$ is one when the prediction is correct. Summing rewards favors sequences that reach a correct prediction early and sustain it over the $K_{\max}-1$ decisions. Alongside this route-level feedback, we test each possible next image at a sampled history with the feedback recognizer. The pairwise loss $\operatorname{softplus}(s_- - s_+)$ favors candidates with a correct next prediction ($s_+$) over those with an incorrect one ($s_-$)~\cite{ranknet}.

For each of the 49 brands with multiple models, we initialize a specialist from the global weights $\psi_g$ and continue training on that brand with both objectives. Each specialist learns which observations help distinguish models within its brand; its scores still depend on the current model probabilities. For deployment, we fit the recognizer on all training cars with regularization selected on validation. Its probabilities $\mathbf p_k$ guide checkpoint selection and test-time replay.

\subsection{Inference}
\label{sec:inference}

All learned parameters are fixed at test time. Algorithm~\ref{alg:active-recognition} starts from the first crop and the coordinates of the recorded candidates. From the acquired crops, the deployment recognizer computes $\mathbf p_k$. Summing model probabilities within each brand gives the leading brand $\hat b_k$. Its specialist supplies the policy weights $\psi_k$ when available; otherwise, selection uses the global policy $\psi_g$.
Label hierarchies can guide the level of detail in a prediction~\cite{flamingo}. Here, the predicted brand guides acquisition while the recognizer considers all 315 labels. The chosen policy scores the unvisited centers and commits to $i^\star=\argmax_{i\in U_k}s_{i,k}$ before the replay reveals its image. The image joins $H_k$, and the index moves from $U_k$ to $G_k$. The next iteration updates the prediction and can switch between the trained policies. The process stops at the given image budget $K\le K_{\max}$.

\section{Experiments}
\label{sec:experiments}

\begin{table}[t]
\centering\small\setlength{\tabcolsep}{3pt}
\caption{\textbf{Single-image aerial recognition.} All methods use the same five starts per test car. Closed-set brand accuracy follows the predicted model. Open-name model scores use strict matching. $\pm$ is the sample standard deviation over five starts ($\dagger$) or three training seeds. Bold marks the best closed-set scores.}
\label{tab:single}
\begin{tabular*}{\linewidth}{@{\extracolsep{\fill}}lrr@{}}\toprule
Method & \multicolumn{1}{c}{Model (\%) $\uparrow$} & \multicolumn{1}{c}{Brand (\%) $\uparrow$} \\
\midrule
\multicolumn{3}{c}{\itshape Open-name baselines · multimodal models} \\
\mbox{Qwen3.5-9B}$^{\dagger}$ & 4.44\scoreunc{0.54} & 20.67\scoreunc{0.96} \\
\mbox{GPT-6.1-Sol}$^{\dagger}$ & 6.41\scoreunc{1.30} & 18.29\scoreunc{1.33} \\
\midrule
\multicolumn{3}{c}{\itshape Closed-set baselines · fixed DINOv3 features} \\
Ridge, all-view training & \scoreplain{48.44} & \scoreplain{67.46} \\
Ridge, multi-budget training & \scoreplain{48.86} & \scoreplain{70.16} \\
Set Transformer~\cite{st} & 46.40\scoreunc{0.99} & 68.79\scoreunc{0.73} \\
Set Transformer, adaptive & 47.23\scoreunc{1.01} & 68.80\scoreunc{0.52} \\
Set Transformer, per-view & 46.16\scoreunc{1.55} & 68.55\scoreunc{1.80} \\
Per-view MLP & 49.85\scoreunc{0.59} & 71.14\scoreunc{0.42} \\
\midrule
\multicolumn{3}{c}{\itshape Ablations of metric ridge (Ours)} \\
w/o balancing and metric & \scoreplain{37.02} & \scoreplain{64.38} \\
w/o within-class metric & \scoreplain{49.49} & \scoreplain{70.73} \\
w/o class balancing & \scoreplain{43.17} & \scoreplain{69.59} \\
\midrule
\oursrow \textbf{Metric ridge (Ours)} & \scoreplain{\textbf{51.62}} & \scoreplain{\textbf{71.75}} \\
\bottomrule\end{tabular*}
\end{table}

\subsection{Evaluation protocol}

Each of the 438 test cars has five shared starting views. We average accuracy over starts within a car, then over cars of the same model, and finally give all 315 models equal weight. The two-image result measures the first selection, and the mean over budgets 1--16 measures accuracy along the route. For open-name models, we compute one class-averaged accuracy per start and report the mean and sample standard deviation over the five starts. For methods trained with three seeds, we report the standard deviation.

\subsection{Baselines and controls}
\label{sec:baselines}

We evaluate two parts of our framework: combining acquired views and selecting where to observe next. Recognizers receive the same crops, and selectors share our fixed recognizer. The random row in Table~\ref{tab:multi} links the comparisons by applying our reader to the shared random prefixes.

\textbf{Recognition.} The open-name rows ask how much general-purpose vision-language models can recognize without a list of candidate labels. On the same image prefix, voting pools independently generated names, while joint input lets the model use all the images to produce one answer.

For closed-set recognition, the models use the same frozen DINOv3 features and predict among the same model classes. All-view ridge learns from one feature mean per training car. Multi-budget ridge instead learns from feature means of random prefixes of different lengths, closer to the partial observations at test time. Set Transformer uses cross-view attention to combine features. Its adaptive variant keeps the architecture and allocates more training images to cars for which extra views reduce the recognition loss. The per-view variant uses the Transformer's single-image encoder and averages its outputs. The multilayer perceptron (MLP) follows the same pooling rule with a simpler per-image mapping. To isolate our reader's own components, we refit it with class balancing and the within-class metric removed individually or together (Table~\ref{tab:single}).

\textbf{Acquisition.} Random sampling measures the gain from collecting more views. Geometry coverage tests whether spreading the views helps. It chooses the candidate farthest from its nearest visited position in direction and log range. For MAFR replay~\cite{mafr}, we group the recorded positions into angular and range bins, sample one representative per occupied bin, and train its gated recurrent unit (GRU) system to choose among them. All routes use our reader. To isolate the effect of brand adaptation, we compare brand routing with the original global policy and with a global policy trained on all brands for as many extra updates as a single specialist.

\subsection{Recognition results}
\begin{table}[t]
\centering
\caption{\textbf{Multi-image model accuracy (\%).} Fixed inputs use shared random views; other rows share our recognizer. Avg. averages budgets 1--16. Open-name scores ($\dagger$) use strict matching. $\pm$ is the sample standard deviation over five starts ($\dagger$) or three training seeds. Bold marks the best shared-recognizer scores.}
\label{tab:multi}\label{tab:active}
{\footnotesize\setlength{\tabcolsep}{1.7pt}
\begin{tabular}{@{}clrrr@{}}
\toprule
 & Method & \multicolumn{1}{c}{$K=2$} & \multicolumn{1}{c}{Avg.} & \multicolumn{1}{c}{$K=16$} \\
\midrule
\multirow{10}{*}{\rotatebox[origin=c]{90}{\scriptsize Fixed input}} & Qwen3.5-9B (vote)$^{\dagger}$ & 3.90\scoreunc{0.58} & 6.03\scoreunc{0.30} & 7.05\scoreunc{0.57} \\
 & Qwen3.5-9B (joint)$^{\dagger}$ & 7.02\scoreunc{1.05} & 11.24\scoreunc{0.79} & 9.17\scoreunc{1.14} \\
 & GPT-6.1-Sol (vote)$^{\dagger}$ & 5.84\scoreunc{1.11} & 9.76\scoreunc{0.64} & 11.97\scoreunc{0.43} \\
 & GPT-6.1-Sol (joint)$^{\dagger}$ & 11.17\scoreunc{1.58} & 28.17\scoreunc{0.58} & 40.06\scoreunc{0.90} \\
\addlinespace[1pt]
 & Ridge (all views) & \scoreplain{56.67} & \scoreplain{64.46} & \scoreplain{67.14} \\
 & Ridge (multi-budget) & \scoreplain{56.25} & \scoreplain{61.48} & \scoreplain{63.97} \\
 & Set Transformer~\cite{st} & 55.11\scoreunc{1.10} & 61.02\scoreunc{0.75} & 63.88\scoreunc{0.97} \\
 & Set Transformer (adaptive) & 55.52\scoreunc{1.31} & 62.16\scoreunc{0.89} & 65.56\scoreunc{0.65} \\
 & Set Transformer (per-view) & 51.66\scoreunc{1.24} & 57.07\scoreunc{1.14} & 59.33\scoreunc{1.28} \\
 & Per-view MLP & 55.97\scoreunc{0.22} & 60.38\scoreunc{0.30} & 62.21\scoreunc{0.21} \\
\midrule
\multirow{3}{*}{\rotatebox[origin=c]{90}{\scriptsize Baselines}} & Random sampling & \scoreplain{62.32} & \scoreplain{68.15} & \scoreplain{71.17} \\
 & Geometry coverage & \scoreplain{65.81} & \scoreplain{69.41} & \scoreplain{71.59} \\
 & MAFR replay~\cite{mafr} & 64.04\scoreunc{2.75} & 70.20\scoreunc{0.67} & 73.19\scoreunc{0.60} \\
\midrule
 & w/o brand adaptation & 66.73\scoreunc{0.48} & 70.17\scoreunc{0.08} & 72.19\scoreunc{0.33} \\
 & Global (+1,000 updates) & \textbf{66.92}\scoreunc{0.18} & 69.83\scoreunc{0.40} & 72.24\scoreunc{0.45} \\
\rowcolor{oursrow}\cellcolor{white}\multirow{-3}{*}{\rotatebox[origin=c]{90}{\scriptsize Routing}} & \textbf{Brand routing (Ours)} & 66.26\scoreunc{0.46} & \textbf{71.05}\scoreunc{0.47} & \textbf{73.96}\scoreunc{0.97} \\
\bottomrule
\end{tabular}}
\end{table}

\begin{figure}[t]
\centering
\includegraphics[width=\linewidth]{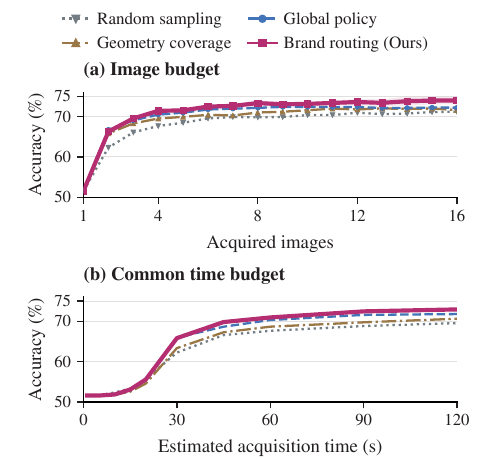}
\caption{\textbf{Accuracy by acquisition budget.} All methods share the recognizer and first views. Time includes travel between reconstructed camera centers and a fixed capture time. Shading in (a) shows the standard deviation across seeds.}
\label{fig:budget}
\end{figure}

Aerial recognition has to work for models represented by only a few training cars. With DINOv3 features held fixed, our single-view ablations show a larger gain from class balancing than from the within-class metric (Table~\ref{tab:single}). Balancing gives models with few training cars the same total weight as more common models. The within-class metric adds a further gain by downweighting feature directions that vary among examples of the same model.

With more crops, the reader has to combine evidence that may be split across views. Under the same random prefixes, joint reading improves on per-image voting for both vision-language models on average, and our metric-ridge recognizer leads the supervised alternatives (Table~\ref{tab:multi}). Thus a stronger reader alone can make better use of the same route. We keep that reader fixed below so any further gain comes from which observations it receives.

\begin{figure*}[!t]
\centering
\includegraphics[width=.90\textwidth]{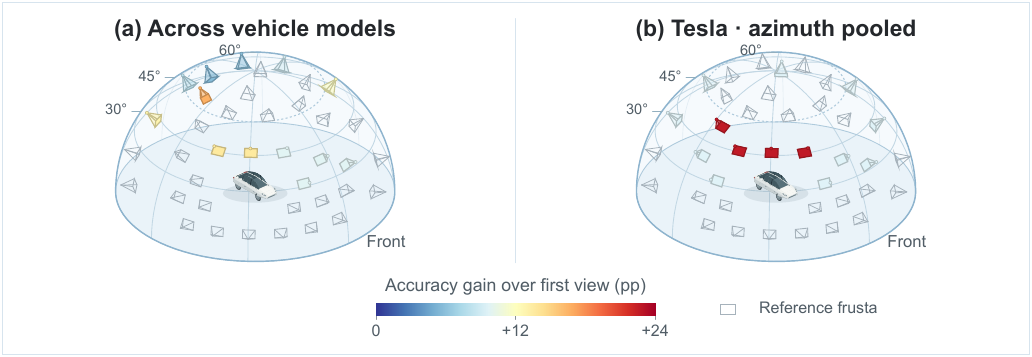}
\caption{\textbf{Useful second views after a mid-elevation start.} Color shows test accuracy gain over the first crop in percentage points (pp). (a) Viewing regions across models. (b) Tesla elevation bands, pooling azimuths. Hollow frusta mark positions without a displayed gain.}
\label{fig:routes}
\end{figure*}

\subsection{Active selection results}
\label{sec:active-results}

\textbf{Image budget.} The value of spatial selection is clearest early in the route. The global policy's advantage over random sampling peaks at the first selected view and narrows as more images arrive (Figure~\ref{fig:budget}). Geometry coverage captures much of this early gain. Our learned scorer improves further on this strong rule, with route-average accuracy comparable to MAFR replay (Table~\ref{tab:multi}).

Brand adaptation contributes more as evidence accumulates. Brand routing starts slightly behind the global policy, then overtakes both global variants as more views arrive. As the sequence progresses, the router identifies the brand more reliably. The clearest improvement is in distinguishing models within the same brand.

In the saved routes, the brand estimate used for routing is correct on about three quarters of first views and nearly nine in ten two-view prefixes. Thus, by the third view, the system more often draws on the target brand's specialist. The recognizer still considers all model labels. With that recognizer fixed, the later advantage over continued global training comes from the observations selected.

\textbf{Estimated acquisition time.} Useful observations also have to be reached. At the same estimated time budget, the global policy improves on random sampling early in the route, and brand routing leads at longer budgets (Figure~\ref{fig:budget}b).

The time curves use the same routes as the image-budget curves. At each deadline, we score the views already acquired, using the distance between successive camera centers to estimate travel and allowing a fixed time for each capture. This comparison tests whether the recognition gains still hold once reaching each selected viewpoint takes time.

\section{Viewpoint guidance}
\label{sec:spatial-results}

We next relate our policy's behavior to the viewing regions that provide additional evidence. Brand routing visits upper-oblique positions more often than the global policy, particularly the $45^\circ$--$60^\circ$ band during the first three selections. Both routes have nearly the same share of remaining candidates in that band, so the difference reflects selection.

Section~\ref{sec:analysis} compares smaller and larger changes in elevation. Here we fix the starting band and ask which band to visit next. We match pairs of candidate second views in azimuth and range, selecting the closest match before looking at either candidate's prediction.

\subsection{Guidance across models}

After a mid-elevation start, choosing another view in the $30^\circ$--$60^\circ$ band improves accuracy by 3.68 points over choosing a higher view. Figure~\ref{fig:routes}a shows where adding a crop improves on the first view alone. Gains appear in frontal, side, and rear sectors, so the useful part of the mid-elevation band extends beyond the front of the car.

Across 1,248 matched starts, the result favors seeking another useful sector within the mid-elevation band.

The preference is weaker when the first view is already high. In those pairs, mid-elevation additions only narrowly lead high ones, and the frontal versus rear comparison offers no clear preference across models. Our policy therefore compares the spatial position of each candidate with those of the views already acquired.

\subsection{Tesla case study}

Among the Tesla cars, the $45^\circ$--$60^\circ$ band gives the largest mean gain after a mid-elevation start in both validation and test (Figure~\ref{fig:routes}b). This gives us a region for the second view, while the seven test cars show different viewing preferences across models. Model 3 and the refreshed Model Y (labeled Model Y+) benefit more from mid-elevation additions, while the earlier Model Y benefits more from higher ones. The high-view advantage for Model Y in Figure~\ref{fig:mainviewmaps} can therefore carry over when a first view is already available.

For Tesla, mid-elevation additions are also favored after a high start in validation and test. Individual models nevertheless differ in which elevation adds the most. Our policy uses both levels: the predicted brand selects a specialist, while the model probabilities indicate which models the next observation may need to distinguish.

\section{Conclusion}

This paper presents \datasetname{}, linking real aerial vehicle images to model labels, vehicle identities, and metric camera centers. Our spatial analyses reveal model-dependent viewing preferences and the importance of the starting observation. In replay, learned selection improves on random acquisition, especially early in the route, while brand-specific adaptation improves recognition as evidence accumulates. Paired comparisons favor a second mid-elevation view after a mid-elevation start; the Tesla case study shows how model differences refine this guidance. Together, our dataset, spatial analysis, and framework show how choosing the next view can improve aerial vehicle recognition.

\nolinenumbers
\section*{LLM Usage Statement}
We used OpenAI ChatGPT for feedback on a manuscript draft and OpenAI Codex to help draft and revise the text, check references, write code to process evaluation outputs, and prepare figures. We evaluated Qwen3.5-9B and GPT-6.1-Sol as open-name recognition baselines. The authors take responsibility \mbox{for the submitted work.}

{\small
\bibliographystyle{ieeenat_fullname}
\bibliography{main}
}
\clearpage
\appendix
\setcounter{section}{0}
\renewcommand{\thesection}{S\arabic{section}}
\setcounter{figure}{0}
\renewcommand{\thefigure}{S\arabic{figure}}
\renewcommand{\theHfigure}{S\arabic{figure}}
\setcounter{table}{0}
\renewcommand{\thetable}{S\arabic{table}}
\renewcommand{\theHtable}{S\arabic{table}}
\setcounter{equation}{0}
\renewcommand{\theequation}{S\arabic{equation}}
\renewcommand{\theHequation}{S\arabic{equation}}
\renewcommand{\thepage}{S\arabic{page}}
\setcounter{page}{1}
\onecolumn
\captionsetup{hypcap=false}
\section*{Supplementary material}

\section{Brand and model inventory}
\label{sec:inventory}
Tables~\ref{tab:dataset-brand-summary} and~\ref{tab:dataset-model-inventory} list all 68 brands and 315 models in the benchmark and their vehicle counts by split.
\begingroup
\small
\setlength{\tabcolsep}{4pt}
\renewcommand{\arraystretch}{1.12}
\setlength{\LTcapwidth}{\linewidth}
\begin{longtable}{@{}>{\raggedright\arraybackslash}p{0.30\linewidth}rrrrr@{}}
\caption{Complete brand-level summary of the same subset. The Classes column reports the number of model classes; Train, Val, and Test count physical vehicles. Every listed brand is represented in every split.}\label{tab:dataset-brand-summary}\\
\toprule
\textbf{Brand} & \textbf{Classes} & \textbf{Train} & \textbf{Val} & \textbf{Test} & \textbf{Total} \\
\midrule
\endfirsthead
\multicolumn{6}{l}{\tablename\ \thetable\ (continued)}\\
\toprule
\textbf{Brand} & \textbf{Classes} & \textbf{Train} & \textbf{Val} & \textbf{Test} & \textbf{Total} \\
\midrule
\endhead
\midrule
\multicolumn{6}{r}{Continued on next page}\\
\endfoot
\bottomrule
\endlastfoot
AION & 2 & 5 & 2 & 2 & 9 \\
\addlinespace[2pt]
AITO & 6 & 22 & 8 & 7 & 37 \\
\addlinespace[2pt]
ARCFOX & 1 & 2 & 1 & 1 & 4 \\
\addlinespace[2pt]
Audi & 11 & 42 & 17 & 17 & 76 \\
\addlinespace[2pt]
AVATR & 2 & 6 & 2 & 2 & 10 \\
\addlinespace[2pt]
Baojun & 1 & 1 & 1 & 1 & 3 \\
\addlinespace[2pt]
BMW & 12 & 54 & 20 & 19 & 93 \\
\addlinespace[2pt]
Buick & 10 & 49 & 18 & 17 & 84 \\
\addlinespace[2pt]
BYD & 21 & 98 & 35 & 35 & 168 \\
\addlinespace[2pt]
Cadillac & 6 & 19 & 8 & 7 & 34 \\
\addlinespace[2pt]
Changan & 4 & 20 & 6 & 7 & 33 \\
\addlinespace[2pt]
Chery & 4 & 4 & 4 & 4 & 12 \\
\addlinespace[2pt]
Chevrolet & 8 & 31 & 11 & 10 & 52 \\
\addlinespace[2pt]
DEEPAL & 2 & 3 & 2 & 2 & 7 \\
\addlinespace[2pt]
Denza & 1 & 2 & 1 & 1 & 4 \\
\addlinespace[2pt]
DFSK & 1 & 1 & 1 & 1 & 3 \\
\addlinespace[2pt]
Ford & 6 & 22 & 8 & 9 & 39 \\
\addlinespace[2pt]
Formula Leopard & 2 & 2 & 2 & 2 & 6 \\
\addlinespace[2pt]
FORTHING & 1 & 1 & 1 & 1 & 3 \\
\addlinespace[2pt]
Galaxy & 1 & 1 & 1 & 1 & 3 \\
\addlinespace[2pt]
Geely & 12 & 31 & 15 & 15 & 61 \\
\addlinespace[2pt]
Haval & 4 & 10 & 5 & 5 & 20 \\
\addlinespace[2pt]
Honda & 11 & 41 & 15 & 15 & 71 \\
\addlinespace[2pt]
HONGQI & 3 & 7 & 3 & 3 & 13 \\
\addlinespace[2pt]
Hyundai & 7 & 24 & 8 & 10 & 42 \\
\addlinespace[2pt]
iCAR & 1 & 1 & 1 & 1 & 3 \\
\addlinespace[2pt]
IM Motors & 2 & 8 & 3 & 2 & 13 \\
\addlinespace[2pt]
JETOUR & 1 & 1 & 1 & 1 & 3 \\
\addlinespace[2pt]
Jinbei & 1 & 1 & 1 & 1 & 3 \\
\addlinespace[2pt]
JMC & 1 & 1 & 1 & 1 & 3 \\
\addlinespace[2pt]
Kia & 2 & 4 & 2 & 2 & 8 \\
\addlinespace[2pt]
Land Rover & 2 & 3 & 2 & 2 & 7 \\
\addlinespace[2pt]
Leapmotor & 3 & 10 & 4 & 4 & 18 \\
\addlinespace[2pt]
Lexus & 5 & 20 & 7 & 7 & 34 \\
\addlinespace[2pt]
Li Auto & 6 & 20 & 7 & 7 & 34 \\
\addlinespace[2pt]
Lincoln & 2 & 8 & 2 & 3 & 13 \\
\addlinespace[2pt]
LUXEED & 1 & 6 & 2 & 2 & 10 \\
\addlinespace[2pt]
Lynk \& Co & 5 & 12 & 6 & 7 & 25 \\
\addlinespace[2pt]
MAXUS & 1 & 1 & 1 & 1 & 3 \\
\addlinespace[2pt]
Mazda & 6 & 15 & 7 & 7 & 29 \\
\addlinespace[2pt]
Mercedes-Benz & 12 & 40 & 18 & 17 & 75 \\
\addlinespace[2pt]
MG & 3 & 9 & 4 & 3 & 16 \\
\addlinespace[2pt]
MINI & 2 & 3 & 2 & 2 & 7 \\
\addlinespace[2pt]
Mitsubishi & 1 & 1 & 1 & 1 & 3 \\
\addlinespace[2pt]
Neta & 1 & 2 & 1 & 1 & 4 \\
\addlinespace[2pt]
NIO & 8 & 34 & 11 & 12 & 57 \\
\addlinespace[2pt]
Nissan & 6 & 30 & 11 & 10 & 51 \\
\addlinespace[2pt]
ONVO & 2 & 8 & 3 & 3 & 14 \\
\addlinespace[2pt]
Ora & 1 & 5 & 2 & 2 & 9 \\
\addlinespace[2pt]
Peugeot & 2 & 5 & 3 & 2 & 10 \\
\addlinespace[2pt]
Porsche & 3 & 6 & 3 & 3 & 12 \\
\addlinespace[2pt]
Rising Auto & 2 & 3 & 2 & 2 & 7 \\
\addlinespace[2pt]
ROEWE & 9 & 26 & 11 & 12 & 49 \\
\addlinespace[2pt]
Skoda & 9 & 26 & 10 & 11 & 47 \\
\addlinespace[2pt]
smart & 1 & 6 & 2 & 2 & 10 \\
\addlinespace[2pt]
STELATO & 2 & 2 & 2 & 2 & 6 \\
\addlinespace[2pt]
Subaru & 1 & 5 & 2 & 1 & 8 \\
\addlinespace[2pt]
Tesla & 4 & 19 & 7 & 7 & 33 \\
\addlinespace[2pt]
Toyota & 12 & 48 & 18 & 18 & 84 \\
\addlinespace[2pt]
Trumpchi & 1 & 3 & 1 & 1 & 5 \\
\addlinespace[2pt]
Volkswagen & 26 & 122 & 43 & 41 & 206 \\
\addlinespace[2pt]
Volvo & 5 & 23 & 8 & 8 & 39 \\
\addlinespace[2pt]
VOYAH & 1 & 3 & 1 & 1 & 5 \\
\addlinespace[2pt]
WEY & 2 & 2 & 2 & 2 & 6 \\
\addlinespace[2pt]
Wuling & 7 & 18 & 7 & 9 & 34 \\
\addlinespace[2pt]
Xiaomi & 2 & 12 & 4 & 4 & 20 \\
\addlinespace[2pt]
XPENG & 7 & 24 & 10 & 10 & 44 \\
\addlinespace[2pt]
ZEEKR & 5 & 26 & 9 & 9 & 44 \\
\midrule
\textbf{Total (68 brands)} & \textbf{315} & \textbf{1120} & \textbf{440} & \textbf{438} & \textbf{1998} \\
\end{longtable}
\endgroup
\clearpage
\begingroup
\small
\setlength{\tabcolsep}{4pt}
\renewcommand{\arraystretch}{1.12}
\setlength{\LTcapwidth}{\linewidth}
\begin{longtable}{@{}r>{\raggedright\arraybackslash}p{0.16\linewidth}>{\raggedright\arraybackslash}p{0.40\linewidth}rrrr@{}}
\caption{Complete model inventory. IDs follow the classification index, and model names retain the annotated designations. Counts are individual vehicles in each split.}\label{tab:dataset-model-inventory}\\
\toprule
\textbf{ID} & \textbf{Brand} & \textbf{Model} & \textbf{Train} & \textbf{Val} & \textbf{Test} & \textbf{Total} \\
\midrule
\endfirsthead
\multicolumn{7}{l}{\tablename\ \thetable\ (continued)}\\
\toprule
\textbf{ID} & \textbf{Brand} & \textbf{Model} & \textbf{Train} & \textbf{Val} & \textbf{Test} & \textbf{Total} \\
\midrule
\endhead
\midrule
\multicolumn{7}{r}{Continued on next page}\\
\endfoot
\bottomrule
\endlastfoot
213 & AION & S & 1 & 1 & 1 & 3 \\
295 & AION & Y & 4 & 1 & 1 & 6 \\
\addlinespace[2pt]
97 & AITO & Wenjie M5 & 2 & 1 & 1 & 4 \\
307 & AITO & Wenjie M5 & 4 & 2 & 1 & 7 \\
252 & AITO & M6 & 3 & 1 & 1 & 5 \\
94 & AITO & M7 & 6 & 2 & 2 & 10 \\
155 & AITO & M8 & 3 & 1 & 1 & 5 \\
204 & AITO & M9 & 4 & 1 & 1 & 6 \\
\addlinespace[2pt]
244 & ARCFOX & Alpha T5 & 2 & 1 & 1 & 4 \\
\addlinespace[2pt]
101 & Audi & A3 & 6 & 2 & 2 & 10 \\
31 & Audi & A4 & 1 & 1 & 1 & 3 \\
53 & Audi & A4L & 6 & 2 & 2 & 10 \\
313 & Audi & A5 (Imported) & 2 & 1 & 1 & 4 \\
134 & Audi & A5L Sportback & 2 & 1 & 1 & 4 \\
74 & Audi & A6L & 6 & 2 & 2 & 10 \\
299 & Audi & Q2L & 1 & 1 & 1 & 3 \\
59 & Audi & Q3 & 6 & 2 & 2 & 10 \\
86 & Audi & Q4 e-tron & 1 & 1 & 1 & 3 \\
224 & Audi & Q5 & 5 & 2 & 2 & 9 \\
23 & Audi & Q5L & 6 & 2 & 2 & 10 \\
\addlinespace[2pt]
25 & AVATR & 07 & 4 & 1 & 1 & 6 \\
131 & AVATR & 12 & 2 & 1 & 1 & 4 \\
\addlinespace[2pt]
5 & Baojun & 730 & 1 & 1 & 1 & 3 \\
\addlinespace[2pt]
233 & BMW & 3 Series & 6 & 2 & 2 & 10 \\
232 & BMW & 4 Series & 5 & 2 & 1 & 8 \\
171 & BMW & 5 Series & 6 & 2 & 2 & 10 \\
12 & BMW & 6 Series GT & 1 & 1 & 1 & 3 \\
93 & BMW & i3 & 5 & 2 & 2 & 9 \\
247 & BMW & iX3 & 4 & 2 & 1 & 7 \\
172 & BMW & X1 & 6 & 2 & 2 & 10 \\
1 & BMW & X1 PHEV & 2 & 1 & 1 & 4 \\
91 & BMW & X3 & 6 & 2 & 2 & 10 \\
84 & BMW & X3 (Imported) & 4 & 1 & 2 & 7 \\
129 & BMW & X4 & 3 & 1 & 1 & 5 \\
217 & BMW & X5 & 6 & 2 & 2 & 10 \\
\addlinespace[2pt]
56 & Buick & E5 & 3 & 1 & 1 & 5 \\
115 & Buick & Envision & 4 & 2 & 1 & 7 \\
230 & Buick & Envision Plus & 6 & 2 & 2 & 10 \\
7 & Buick & Excelle & 1 & 1 & 1 & 3 \\
300 & Buick & Excelle GT & 6 & 2 & 2 & 10 \\
85 & Buick & GL8 & 6 & 2 & 2 & 10 \\
267 & Buick & LaCrosse & 5 & 2 & 2 & 9 \\
216 & Buick & Regal & 6 & 2 & 2 & 10 \\
88 & Buick & VELITE 6 & 6 & 2 & 2 & 10 \\
68 & Buick & Verano & 6 & 2 & 2 & 10 \\
\addlinespace[2pt]
254 & BYD & 05 & 1 & 1 & 1 & 3 \\
36 & BYD & Dolphin & 6 & 2 & 2 & 10 \\
200 & BYD & e2 & 4 & 1 & 1 & 6 \\
302 & BYD & Han & 6 & 2 & 2 & 10 \\
309 & BYD & Qin & 5 & 2 & 2 & 9 \\
150 & BYD & Qin New Energy & 2 & 1 & 1 & 4 \\
146 & BYD & Qin L & 5 & 1 & 2 & 8 \\
264 & BYD & Qin PLUS & 6 & 2 & 2 & 10 \\
231 & BYD & Seal & 6 & 2 & 2 & 10 \\
67 & BYD & Seal 06 & 1 & 1 & 1 & 3 \\
280 & BYD & Seal 06 GT & 1 & 1 & 1 & 3 \\
20 & BYD & Sealion 06 & 6 & 2 & 2 & 10 \\
58 & BYD & Song & 6 & 2 & 2 & 10 \\
55 & BYD & Song L & 5 & 2 & 2 & 9 \\
18 & BYD & Song PLUS & 6 & 2 & 2 & 10 \\
162 & BYD & Song Pro DM-i & 6 & 2 & 2 & 10 \\
120 & BYD & Tang & 6 & 2 & 2 & 10 \\
253 & BYD & Tang New Energy & 6 & 2 & 2 & 10 \\
203 & BYD & Yuan & 4 & 1 & 1 & 6 \\
202 & BYD & Yuan PLUS & 6 & 2 & 2 & 10 \\
229 & BYD & Yuan UP & 4 & 2 & 1 & 7 \\
\addlinespace[2pt]
151 & Cadillac & ATS-L & 3 & 1 & 1 & 5 \\
242 & Cadillac & CT5 & 3 & 1 & 1 & 5 \\
192 & Cadillac & XT4 & 4 & 2 & 1 & 7 \\
189 & Cadillac & XT5 & 6 & 2 & 2 & 10 \\
126 & Cadillac & XT6 & 1 & 1 & 1 & 3 \\
152 & Cadillac & XTS & 2 & 1 & 1 & 4 \\
\addlinespace[2pt]
109 & Changan & CS75 & 6 & 2 & 2 & 10 \\
263 & Changan & CS75 PLUS & 6 & 2 & 2 & 10 \\
92 & Changan & Eado & 5 & 1 & 2 & 8 \\
266 & Changan & S & 3 & 1 & 1 & 5 \\
\addlinespace[2pt]
250 & Chery & 3x & 1 & 1 & 1 & 3 \\
174 & Chery & Arrizo 5 & 1 & 1 & 1 & 3 \\
285 & Chery & Arrizo 8 & 1 & 1 & 1 & 3 \\
2 & Chery & Little Ant & 1 & 1 & 1 & 3 \\
\addlinespace[2pt]
137 & Chevrolet & Captiva & 2 & 1 & 1 & 4 \\
206 & Chevrolet & Cavalier & 3 & 1 & 1 & 5 \\
186 & Chevrolet & Cruze & 6 & 2 & 2 & 10 \\
138 & Chevrolet & Equinox & 6 & 2 & 2 & 10 \\
227 & Chevrolet & Malibu & 6 & 2 & 1 & 9 \\
13 & Chevrolet & Malibu XL & 2 & 1 & 1 & 4 \\
312 & Chevrolet & Sail & 2 & 1 & 1 & 4 \\
130 & Chevrolet & Tracker & 4 & 1 & 1 & 6 \\
\addlinespace[2pt]
99 & DEEPAL & S05 & 1 & 1 & 1 & 3 \\
279 & DEEPAL & S07 & 2 & 1 & 1 & 4 \\
\addlinespace[2pt]
240 & Denza & D9 & 2 & 1 & 1 & 4 \\
\addlinespace[2pt]
160 & DFSK & K07S & 1 & 1 & 1 & 3 \\
\addlinespace[2pt]
281 & Ford & Escape & 1 & 1 & 1 & 3 \\
235 & Ford & Escort & 5 & 1 & 2 & 8 \\
273 & Ford & Focus & 6 & 2 & 2 & 10 \\
184 & Ford & Kuga & 5 & 2 & 2 & 9 \\
237 & Ford & Mondeo & 4 & 1 & 1 & 6 \\
196 & Ford & Mustang & 1 & 1 & 1 & 3 \\
\addlinespace[2pt]
219 & Formula Leopard & Tai 3 & 1 & 1 & 1 & 3 \\
194 & Formula Leopard & Tai 7 & 1 & 1 & 1 & 3 \\
\addlinespace[2pt]
297 & FORTHING & Lingzhi & 1 & 1 & 1 & 3 \\
\addlinespace[2pt]
208 & Galaxy & E5 & 1 & 1 & 1 & 3 \\
\addlinespace[2pt]
287 & Geely & Atlas & 5 & 2 & 2 & 9 \\
83 & Geely & Atlas L & 2 & 1 & 1 & 4 \\
286 & Geely & Coolray & 1 & 1 & 1 & 3 \\
282 & Geely & E5 & 1 & 1 & 1 & 3 \\
275 & Geely & Emgrand & 6 & 2 & 2 & 10 \\
3 & Geely & Emgrand GS & 2 & 1 & 1 & 4 \\
118 & Geely & GL & 1 & 1 & 1 & 3 \\
54 & Geely & ICON & 1 & 1 & 1 & 3 \\
180 & Geely & Preface & 2 & 1 & 1 & 4 \\
127 & Geely & Vision & 2 & 1 & 1 & 4 \\
241 & Geely & Vision X6 & 2 & 1 & 1 & 4 \\
35 & Geely & Xingyue L & 6 & 2 & 2 & 10 \\
\addlinespace[2pt]
71 & Haval & Dargo & 1 & 1 & 1 & 3 \\
117 & Haval & F7 & 2 & 1 & 1 & 4 \\
212 & Haval & H6 & 6 & 2 & 2 & 10 \\
303 & Haval & M6 & 1 & 1 & 1 & 3 \\
\addlinespace[2pt]
265 & Honda & Accord & 6 & 2 & 2 & 10 \\
98 & Honda & Avancier & 3 & 1 & 1 & 5 \\
268 & Honda & Breeze & 1 & 1 & 1 & 3 \\
145 & Honda & Civic & 6 & 2 & 2 & 10 \\
239 & Honda & CR-V & 6 & 2 & 2 & 10 \\
288 & Honda & Fit & 4 & 1 & 1 & 6 \\
41 & Honda & Inspire & 3 & 1 & 1 & 5 \\
57 & Honda & Odyssey & 4 & 1 & 2 & 7 \\
246 & Honda & UR-V & 1 & 1 & 1 & 3 \\
308 & Honda & Vezel & 2 & 1 & 1 & 4 \\
49 & Honda & XR-V & 5 & 2 & 1 & 8 \\
\addlinespace[2pt]
139 & HONGQI & E-QM5 & 1 & 1 & 1 & 3 \\
26 & HONGQI & H5 & 3 & 1 & 1 & 5 \\
210 & HONGQI & HS5 & 3 & 1 & 1 & 5 \\
\addlinespace[2pt]
214 & Hyundai & Elantra (Langdong) & 3 & 1 & 1 & 5 \\
65 & Hyundai & Elantra (Yilante) & 4 & 1 & 2 & 7 \\
81 & Hyundai & Elantra (Yuedong) & 1 & 1 & 1 & 3 \\
153 & Hyundai & ix35 & 5 & 2 & 2 & 9 \\
38 & Hyundai & Mistra & 4 & 1 & 2 & 7 \\
198 & Hyundai & Tucson & 3 & 1 & 1 & 5 \\
121 & Hyundai & Verna & 4 & 1 & 1 & 6 \\
\addlinespace[2pt]
166 & iCAR & V23 & 1 & 1 & 1 & 3 \\
\addlinespace[2pt]
278 & IM Motors & LS6 & 5 & 2 & 1 & 8 \\
116 & IM Motors & LS7 & 3 & 1 & 1 & 5 \\
\addlinespace[2pt]
292 & JETOUR & Traveller & 1 & 1 & 1 & 3 \\
\addlinespace[2pt]
66 & Jinbei & Hiace & 1 & 1 & 1 & 3 \\
\addlinespace[2pt]
73 & JMC & Transit & 1 & 1 & 1 & 3 \\
\addlinespace[2pt]
225 & Kia & K3 & 2 & 1 & 1 & 4 \\
40 & Kia & Sportage & 2 & 1 & 1 & 4 \\
\addlinespace[2pt]
24 & Land Rover & Defender & 1 & 1 & 1 & 3 \\
119 & Land Rover & Range Rover Evoque & 2 & 1 & 1 & 4 \\
\addlinespace[2pt]
256 & Leapmotor & C01 & 2 & 1 & 1 & 4 \\
147 & Leapmotor & C10 & 2 & 1 & 1 & 4 \\
185 & Leapmotor & C11 & 6 & 2 & 2 & 10 \\
\addlinespace[2pt]
284 & Lexus & ES & 6 & 2 & 2 & 10 \\
48 & Lexus & LS & 2 & 1 & 1 & 4 \\
28 & Lexus & NX & 4 & 1 & 1 & 6 \\
15 & Lexus & RX & 6 & 2 & 2 & 10 \\
62 & Lexus & RX Classic & 2 & 1 & 1 & 4 \\
\addlinespace[2pt]
193 & Li Auto & i6 & 4 & 1 & 1 & 6 \\
76 & Li Auto & L6 & 2 & 1 & 1 & 4 \\
215 & Li Auto & L7 & 6 & 2 & 2 & 10 \\
306 & Li Auto & L8 & 2 & 1 & 1 & 4 \\
64 & Li Auto & L9 & 3 & 1 & 1 & 5 \\
228 & Li Auto & ONE & 3 & 1 & 1 & 5 \\
\addlinespace[2pt]
173 & Lincoln & Corsair & 4 & 1 & 1 & 6 \\
178 & Lincoln & Nautilus & 4 & 1 & 2 & 7 \\
\addlinespace[2pt]
123 & LUXEED & R7 & 6 & 2 & 2 & 10 \\
\addlinespace[2pt]
293 & Lynk \& Co & 01 & 4 & 1 & 2 & 7 \\
100 & Lynk \& Co & 03 & 5 & 2 & 2 & 9 \\
87 & Lynk \& Co & 05 & 1 & 1 & 1 & 3 \\
156 & Lynk \& Co & 06 EM-P & 1 & 1 & 1 & 3 \\
305 & Lynk \& Co & Z20 & 1 & 1 & 1 & 3 \\
\addlinespace[2pt]
37 & MAXUS & V80 & 1 & 1 & 1 & 3 \\
\addlinespace[2pt]
149 & Mazda & Atenza & 2 & 1 & 1 & 4 \\
158 & Mazda & CX-4 & 4 & 1 & 1 & 6 \\
80 & Mazda & CX-5 & 1 & 1 & 1 & 3 \\
177 & Mazda & Mazda3 Axela & 6 & 2 & 2 & 10 \\
270 & Mazda & Mazda3 Xingcheng & 1 & 1 & 1 & 3 \\
16 & Mazda & Mazda6 & 1 & 1 & 1 & 3 \\
\addlinespace[2pt]
176 & Mercedes-Benz & AMG & 1 & 1 & 1 & 3 \\
60 & Mercedes-Benz & C-Class & 6 & 2 & 2 & 10 \\
70 & Mercedes-Benz & E-Class & 6 & 2 & 2 & 10 \\
207 & Mercedes-Benz & GLA & 6 & 2 & 2 & 10 \\
161 & Mercedes-Benz & GLB & 5 & 2 & 2 & 9 \\
32 & Mercedes-Benz & GLC & 6 & 2 & 2 & 10 \\
272 & Mercedes-Benz & GLC Coupe & 1 & 1 & 1 & 3 \\
298 & Mercedes-Benz & GLE (Imported) & 1 & 1 & 1 & 3 \\
78 & Mercedes-Benz & GLK & 4 & 2 & 1 & 7 \\
95 & Mercedes-Benz & M-Class & 1 & 1 & 1 & 3 \\
157 & Mercedes-Benz & S-Class & 1 & 1 & 1 & 3 \\
108 & Mercedes-Benz & Vito & 2 & 1 & 1 & 4 \\
\addlinespace[2pt]
170 & MG & MG4 EV & 4 & 2 & 1 & 7 \\
277 & MG & MG5 & 2 & 1 & 1 & 4 \\
262 & MG & MG6 & 3 & 1 & 1 & 5 \\
\addlinespace[2pt]
220 & MINI & COUNTRYMAN & 2 & 1 & 1 & 4 \\
82 & MINI & MINI & 1 & 1 & 1 & 3 \\
\addlinespace[2pt]
27 & Mitsubishi & Outlander & 1 & 1 & 1 & 3 \\
\addlinespace[2pt]
104 & Neta & X & 2 & 1 & 1 & 4 \\
\addlinespace[2pt]
260 & NIO & EC6 & 4 & 1 & 1 & 6 \\
226 & NIO & ES6 & 6 & 2 & 2 & 10 \\
135 & NIO & ES7 & 5 & 2 & 1 & 8 \\
197 & NIO & ES8 & 4 & 1 & 2 & 7 \\
243 & NIO & ET5 & 4 & 1 & 1 & 6 \\
45 & NIO & ET5T & 6 & 2 & 2 & 10 \\
289 & NIO & ET7 & 1 & 1 & 1 & 3 \\
17 & NIO & firefly & 4 & 1 & 2 & 7 \\
\addlinespace[2pt]
223 & Nissan & Livina & 2 & 1 & 1 & 4 \\
234 & Nissan & Qashqai & 4 & 2 & 1 & 7 \\
165 & Nissan & Sylphy & 6 & 2 & 2 & 10 \\
304 & Nissan & Teana & 6 & 2 & 2 & 10 \\
102 & Nissan & Tiida & 6 & 2 & 2 & 10 \\
294 & Nissan & X-Trail & 6 & 2 & 2 & 10 \\
\addlinespace[2pt]
159 & ONVO & L60 & 5 & 2 & 2 & 9 \\
47 & ONVO & L90 & 3 & 1 & 1 & 5 \\
\addlinespace[2pt]
211 & Ora & Good Cat & 5 & 2 & 2 & 9 \\
\addlinespace[2pt]
311 & Peugeot & 308 & 1 & 1 & 1 & 3 \\
290 & Peugeot & 408 & 4 & 2 & 1 & 7 \\
\addlinespace[2pt]
42 & Porsche & Cayenne & 2 & 1 & 1 & 4 \\
111 & Porsche & Macan & 2 & 1 & 1 & 4 \\
8 & Porsche & Panamera & 2 & 1 & 1 & 4 \\
\addlinespace[2pt]
4 & Rising Auto & ER6 & 1 & 1 & 1 & 3 \\
222 & Rising Auto & MARVEL R & 2 & 1 & 1 & 4 \\
\addlinespace[2pt]
310 & ROEWE & 360 & 1 & 1 & 1 & 3 \\
255 & ROEWE & 550 & 1 & 1 & 1 & 3 \\
269 & ROEWE & e950 & 2 & 1 & 1 & 4 \\
183 & ROEWE & eRX5 & 1 & 1 & 1 & 3 \\
44 & ROEWE & RX5 New Energy & 6 & 2 & 2 & 10 \\
168 & ROEWE & i5 & 4 & 1 & 2 & 7 \\
106 & ROEWE & RX5 & 6 & 2 & 2 & 10 \\
75 & ROEWE & RX5 eMAX & 2 & 1 & 1 & 4 \\
96 & ROEWE & RX5 MAX & 3 & 1 & 1 & 5 \\
\addlinespace[2pt]
167 & Skoda & Kamiq & 2 & 1 & 1 & 4 \\
248 & Skoda & Karoq & 3 & 1 & 1 & 5 \\
191 & Skoda & Kodiaq & 3 & 1 & 1 & 5 \\
276 & Skoda & Octavia & 6 & 2 & 2 & 10 \\
10 & Skoda & Rapid & 2 & 1 & 1 & 4 \\
72 & Skoda & Rapid Spaceback & 2 & 1 & 1 & 4 \\
63 & Skoda & Superb (Haorui) & 1 & 1 & 1 & 3 \\
112 & Skoda & Superb (Supai) & 5 & 1 & 2 & 8 \\
9 & Skoda & Yeti & 2 & 1 & 1 & 4 \\
\addlinespace[2pt]
148 & smart & \#1 & 6 & 2 & 2 & 10 \\
\addlinespace[2pt]
251 & STELATO & S9 & 1 & 1 & 1 & 3 \\
113 & STELATO & S9T & 1 & 1 & 1 & 3 \\
\addlinespace[2pt]
143 & Subaru & Forester & 5 & 2 & 1 & 8 \\
\addlinespace[2pt]
249 & Tesla & Model 3 & 6 & 2 & 2 & 10 \\
238 & Tesla & Model S & 1 & 1 & 1 & 3 \\
257 & Tesla & Model Y & 6 & 2 & 2 & 10 \\
0 & Tesla & Model Y+ & 6 & 2 & 2 & 10 \\
\addlinespace[2pt]
89 & Toyota & Alphard & 1 & 1 & 1 & 3 \\
144 & Toyota & Avalon & 4 & 1 & 1 & 6 \\
140 & Toyota & Camry & 6 & 2 & 2 & 10 \\
50 & Toyota & Corolla & 6 & 2 & 2 & 10 \\
51 & Toyota & Corolla Cross & 1 & 1 & 1 & 3 \\
107 & Toyota & Frontlander & 5 & 1 & 2 & 8 \\
296 & Toyota & Highlander & 6 & 2 & 2 & 10 \\
274 & Toyota & Levin & 6 & 2 & 2 & 10 \\
103 & Toyota & RAV4 & 6 & 2 & 2 & 10 \\
132 & Toyota & Reiz & 1 & 1 & 1 & 3 \\
69 & Toyota & Sienna & 4 & 2 & 1 & 7 \\
29 & Toyota & Wildlander & 2 & 1 & 1 & 4 \\
\addlinespace[2pt]
314 & Trumpchi & GS4 & 3 & 1 & 1 & 5 \\
\addlinespace[2pt]
79 & Volkswagen & Bora & 6 & 2 & 2 & 10 \\
218 & Volkswagen & CC & 2 & 1 & 1 & 4 \\
122 & Volkswagen & Golf & 6 & 2 & 2 & 10 \\
110 & Volkswagen & Golf Sportsvan & 2 & 1 & 1 & 4 \\
33 & Volkswagen & ID.3 & 6 & 2 & 2 & 10 \\
201 & Volkswagen & ID.4 CROZZ & 4 & 2 & 1 & 7 \\
14 & Volkswagen & ID.4 X & 6 & 2 & 2 & 10 \\
258 & Volkswagen & ID.6 X & 4 & 1 & 1 & 6 \\
175 & Volkswagen & Jetta & 5 & 2 & 1 & 8 \\
21 & Volkswagen & Lamando & 2 & 1 & 1 & 4 \\
283 & Volkswagen & Lavida & 6 & 2 & 2 & 10 \\
163 & Volkswagen & Magotan & 6 & 2 & 2 & 10 \\
301 & Volkswagen & Passat & 6 & 2 & 2 & 10 \\
30 & Volkswagen & Passat PHEV & 1 & 1 & 1 & 3 \\
261 & Volkswagen & Phideon & 2 & 1 & 1 & 4 \\
136 & Volkswagen & Polo & 6 & 2 & 2 & 10 \\
77 & Volkswagen & Sagitar & 6 & 2 & 2 & 10 \\
105 & Volkswagen & Santana & 6 & 2 & 2 & 10 \\
43 & Volkswagen & T-Roc & 5 & 2 & 1 & 8 \\
199 & Volkswagen & Tayron & 5 & 1 & 2 & 8 \\
182 & Volkswagen & Teramont & 4 & 1 & 1 & 6 \\
22 & Volkswagen & Tharu & 6 & 2 & 2 & 10 \\
6 & Volkswagen & Tiguan & 6 & 2 & 2 & 10 \\
188 & Volkswagen & Tiguan L & 6 & 2 & 2 & 10 \\
114 & Volkswagen & Tiguan L PHEV & 2 & 1 & 1 & 4 \\
154 & Volkswagen & Touran & 6 & 2 & 2 & 10 \\
\addlinespace[2pt]
141 & Volvo & S60 & 5 & 2 & 2 & 9 \\
133 & Volvo & S90 & 6 & 2 & 2 & 10 \\
90 & Volvo & XC40 & 3 & 1 & 1 & 5 \\
61 & Volvo & XC60 & 6 & 2 & 2 & 10 \\
142 & Volvo & XC90 & 3 & 1 & 1 & 5 \\
\addlinespace[2pt]
187 & VOYAH & FREE & 3 & 1 & 1 & 5 \\
\addlinespace[2pt]
236 & WEY & Gaoshan & 1 & 1 & 1 & 3 \\
34 & WEY & VV6 & 1 & 1 & 1 & 3 \\
\addlinespace[2pt]
195 & Wuling & Bingo & 1 & 1 & 1 & 3 \\
125 & Wuling & Hongguang & 3 & 1 & 1 & 5 \\
19 & Wuling & Hongguang & 4 & 1 & 2 & 7 \\
205 & Wuling & Hongguang V & 2 & 1 & 1 & 4 \\
245 & Wuling & Rongguang & 1 & 1 & 1 & 3 \\
164 & Wuling & Rongguang & 4 & 1 & 2 & 7 \\
124 & Wuling & Sunshine & 3 & 1 & 1 & 5 \\
\addlinespace[2pt]
39 & Xiaomi & SU7 & 6 & 2 & 2 & 10 \\
181 & Xiaomi & YU7 & 6 & 2 & 2 & 10 \\
\addlinespace[2pt]
179 & XPENG & G3 & 2 & 1 & 1 & 4 \\
209 & XPENG & G6 & 6 & 2 & 2 & 10 \\
46 & XPENG & G7 & 1 & 1 & 1 & 3 \\
190 & XPENG & G9 & 2 & 1 & 1 & 4 \\
221 & XPENG & MONA M03 & 5 & 2 & 2 & 9 \\
128 & XPENG & P7 & 6 & 2 & 2 & 10 \\
291 & XPENG & P7+ & 2 & 1 & 1 & 4 \\
\addlinespace[2pt]
11 & ZEEKR & 001 & 6 & 2 & 2 & 10 \\
259 & ZEEKR & 007 & 6 & 2 & 2 & 10 \\
271 & ZEEKR & 007 GT & 2 & 1 & 1 & 4 \\
169 & ZEEKR & 7X & 6 & 2 & 2 & 10 \\
52 & ZEEKR & X & 6 & 2 & 2 & 10 \\
\midrule
\textbf{} & \textbf{} & \textbf{Total (315 classes)} & \textbf{1120} & \textbf{440} & \textbf{438} & \textbf{1998} \\
\end{longtable}
\endgroup

\clearpage
\section{Dataset construction}
\label{sec:dataset-supp}

\paragraph{Subset construction.}
The cleaned source collection contains 268,140 crops from 4,142 annotated vehicle groups. For the evaluation subset, we group crops by vehicle and count repeated records of a source view once. A view is eligible when pose computation succeeds, azimuth and elevation are finite, and range is finite and positive. Of the 138,918 distinct views of the selected vehicles, 21 fail this check. We require at least 16 valid views per vehicle and at least three vehicles per model to provide distinct instances for training, validation, and test. We retain up to ten vehicles per model. For models with more vehicles, the selection favors comparable view counts, similar spatial distributions, and broad coverage. The view-count terms use the within-model dispersion of $\log_2 n_v$ and deviation from a reference count, the median of the per-model median view counts. The distribution term compares normalized azimuth, elevation, and range histograms, and the coverage term uses their entropy. We weight the count dispersion by two and each remaining term by one.

We aim for a 6:2:2 split within each model with at least one vehicle per split. Among feasible assignments, we consider view-count differences and Jensen--Shannon divergence between geometry distributions. Vehicles from a capture project can appear in different splits.

The train, validation, and test splits contain 1,120, 440, and 438 vehicles and 79,077, 29,917, and 29,903 valid views, respectively. Vehicles have 16--201 views, with a median of 66. With eight $45^\circ$ azimuth sectors and elevation boundaries at $30^\circ$ and $60^\circ$, 1,224 vehicles (61.3\%) cover all sectors and all elevation bands when counted separately.

\paragraph{Number of instances per model.}
The numbers of models with one to six training vehicles are 71, 56, 28, 40, 27, and 93, respectively. The test set contains 192 models with one vehicle and 123 with two.

\paragraph{Vehicle frame.}
We take $z=0$ after alignment with drone position and flight-height metadata as the local ground plane. For view $i$, a ray through the vehicle anchor meets this plane at $\mathbf o_i$. The anchor is derived from sparse reconstruction points near the vehicle box or from the box itself. We project the box end midpoints and combine their axes across the track, orienting the consensus axis with the heading annotation. With $R_v$ the forward, left, and up basis of track $v$, we compute $\mathbf c_i=R_v^\top(\mathbf C_i-\mathbf o_i)$ from the project-frame camera center $\mathbf C_i$. The per-view box axes deviate from their track consensus by a median of $2.7^\circ$ before assigning the forward direction.

\subsection{Coverage and split distributions}
\begin{center}
\includegraphics[width=.90\textwidth]{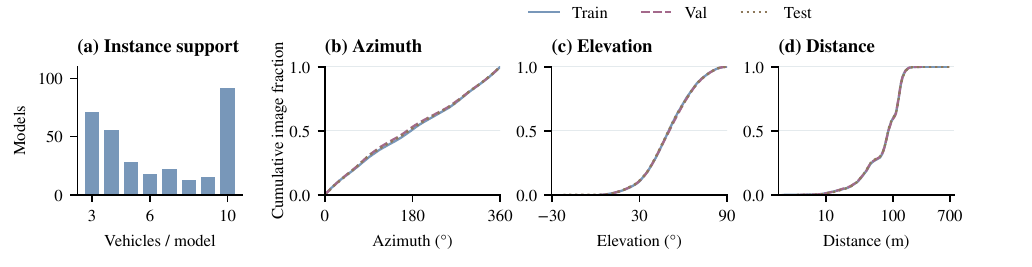}
\captionof{figure}{\textbf{Model instance counts and geometry by split.} (a) Number of vehicles per model. (b)--(d) Cumulative distributions of azimuth, elevation, and range for valid views in each split. The range axis is logarithmic.}
\label{fig:datasetstats}
\end{center}
\begin{center}
\includegraphics[width=.89\textwidth]{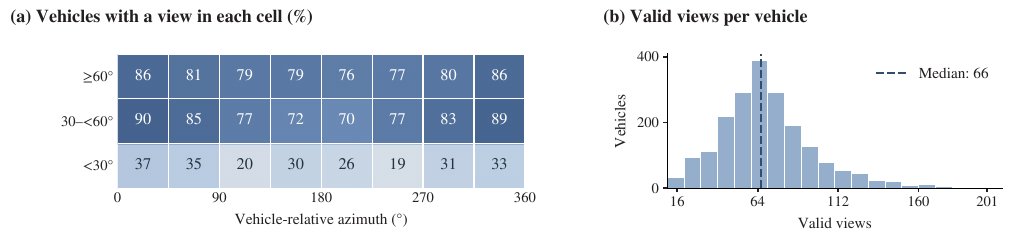}
\captionof{figure}{\textbf{Which directions are available within a single vehicle’s candidate set?} (a) Share of vehicles with at least one view in each angular bin. (b) Distribution of valid view counts per vehicle.}
\label{fig:vehiclecoverage}
\end{center}

\twocolumn
\captionsetup{hypcap=true}
\section{Recognition models}

\paragraph{Image features and sets.}
We separately $L_2$-normalize the frozen DINOv3 ViT-7B class token and mean patch token and concatenate them into an 8,192-dimensional feature. For each training vehicle, we sample four random sequences and use the prefixes of one to 16 images, giving 64 image sets. We average image features in each set, normalize the mean, apply the within-class metric, and normalize again.

\paragraph{Within-class metric.}
We normalize each training vehicle's mean over all its views and center these vectors within models. Let $s_j$ be the nonzero eigenvalues of the residual covariance and $U$ the corresponding orthonormal eigenvectors. We use
\begin{equation}
\begin{aligned}
T &= I+U\left[\operatorname{diag}_j\sqrt{\frac{\tau_m}{s_j+\tau_m}}-I\right]U^\top,\\
\tau_m &= \eta\operatorname{mean}_j(s_j).
\end{aligned}
\end{equation}
Here $I$ denotes an identity matrix of the corresponding dimension. The transform shrinks directions of within-model variation and preserves their orthogonal complement. Smaller $\eta$ increases the shrinkage.

\paragraph{Class-balanced classifier.}
For transformed and normalized set representations $\mathbf z_i$, we fit
\begin{equation}
\min_{W,\mathbf b}\sum_i w_i\|W^\top\mathbf z_i+\mathbf b-\mathbf y_i\|_2^2
+\alpha\|W\|_F^2.
\end{equation}
Here $\mathbf y_i$ is the one-hot vector for model index $y_i$, and $v_i$ identifies the vehicle for set $i$. The penalty $\alpha$ regularizes the weights only. The sample weight is $w_i=V/(C n_{y_i}m_{v_i})$, where $V$ and $C$ count the training vehicles and models, $n_{y_i}$ counts vehicles of model $y_i$, and $m_{v_i}$ counts sampled sets for vehicle $v_i$. Each model receives equal weight, shared equally by its vehicles.

We select $(\eta,\alpha)$ from 55 pairs by validation accuracy averaged over random prefixes of one to 16 views and use $(0.01,1)$. Weighted negative log-likelihood on training feedback gives the temperature 0.008649. Fitting uses features from 78,996 images of 1,120 training vehicles. The final inventory has 79,077 valid views of these vehicles, including 81 additional views pooled from duplicate records.

\paragraph{Supervised recognition comparisons.}
All-view ridge regression uses one normalized feature mean per training vehicle. Multi-budget ridge regression uses normalized means from prefixes of 1, 2, 4, 8, and 16 views. Set Transformer projects the feature to 256 dimensions and uses one layer of four-head self-attention and attention pooling. Its adaptive-sampling variant adjusts training set sizes using the change in negative log-likelihood relative to the number of added views. Per-image variants transform each feature before aggregation. The per-image MLP uses linear layers, GELU, and layer normalization followed by mean aggregation. The neural comparisons use AdamW with learning rate $3\times10^{-4}$ and weight decay 0.01, batch size 16, and 40 epochs of 100 updates each. We select weights by average validation accuracy across image budgets.

\section{View-selection policies}

\paragraph{Candidate scoring and value estimation.}
In Eq.~\ref{eq:pose-embedding}, $\mu_r$ averages the per-vehicle means of log range on the training set. The scale $s_r$ is shared with the geometry coverage baseline. Position, relation, and probability encoders have dimensions $4\!\to\!64\!\to\!64$, $5\!\to\!64\!\to\!64$, and $315\!\to\!64\!\to\!64$. The relation input comprises the difference of the four-dimensional position inputs and the directional inner product. Hidden layers use GELU. We mean-pool observed and remaining position embeddings separately, and average relation embeddings over observed positions. The candidate scorer has dimensions $321\!\to\!64\!\to\!1$. The training value network has dimensions $193\!\to\!64\!\to\!1$ and reads the two sets, model probabilities, and progress. The actor and critic together have 66,562 parameters.

\paragraph{Recognition feedback.}
All policy fits use feedback from the original recognition configuration, $\eta=10$ and $\alpha=1$. Three-fold fitting gives feedback on 1,049 cars from fits that exclude those cars. The remaining 71 cars use the full training fit. We calibrate a common temperature of 0.010158 on training feedback. We later select $\eta=0.01$ for deployment by validation prefix accuracy and use this fit to choose among the saved policy checkpoints.

\paragraph{Optimization and adaptation.}
PPO uses $\gamma=1$, generalized advantage estimation~\cite{gae} with $\lambda=1$, clipping 0.2, and weights 0.5, 0.01, and 1 for value, entropy, and ranking terms, respectively. We clip gradient norm at 1. Each update uses 32 full episodes for three epochs with Adam and learning rate $3\times10^{-4}$. The actor samples from a categorical softmax over available candidates during training and takes the highest score at test time. For ranking, we sample one visited state per episode and cycle through history lengths 1--15. We label all available candidates by whether adding the candidate yields the correct model under the feedback recognizer. We average $\operatorname{softplus}(s_- - s_+)$ over positive--negative pairs in each state, then over states. A state without such a pair contributes zero.

For each seed, we train one global policy and policies for 49 multi-model brands, with 1,000 updates each. Adaptation starts from the original global checkpoint of the corresponding seed and uses a new Adam optimizer. Nineteen single-model brands use the global policy. The continued-training comparison starts from the same original global checkpoint and uses 1,000 further updates on all training vehicles. The full set of specialists takes 49,000 additional updates per seed. A deployed policy bank contains 50 actors of 54,081 parameters each, about 10.3 MiB of weights in FP32. Each acquisition evaluates one actor.

\paragraph{Checkpoint selection for deployment.}
For seeds 42, 43, and 44, we evaluate the saved best and last global checkpoints and the 21 saved checkpoints of each continued and brand-adapted policy. We rank checkpoints by average accuracy from two to 16 views with the deployment recognizer, on all validation vehicles for global policies and the corresponding brand for adapted ones. Ties prefer the original selected checkpoint and then the earliest update.

\paragraph{Geometry coverage.}
Let $\omega_{ij}$ be the angle between the unit directions of $i$ and $j$, and let $r_i,r_j$ be their ranges. We use
\begin{equation}
d^2(i,j)=\left(\frac{\omega_{ij}}{s_\theta}\right)^2+
\left(\frac{\log r_i-\log r_j}{s_r}\right)^2,
\end{equation}
where $s_\theta$ and $s_r$ are the medians of the per-vehicle median angular and absolute log-range distances between view pairs on the training set. We choose the remaining position farthest from its nearest visited position.

\section{Spatial analyses}
\label{sec:spatialsupp}

\subsection{Spatial recognition maps}

We estimate local single-image accuracy within each vehicle and then average vehicles equally within each model. We select models using validation results and display their common support. The azimuth--elevation maps in Figure~\ref{fig:mainviewmaps} pool ranges, use a Gaussian bandwidth of $15^\circ$ on spherical angular distance, and display queries supported by an observation within 2.5 bandwidths for each vehicle in the comparison. For display, each model's lowest and highest accuracies on this common support are mapped to 0 and 100, respectively.

The ranking analysis uses azimuth sectors of $45^\circ$, elevation boundaries at 0, 15, 30, 45, 60, and $75^\circ$, and range boundaries at 0, 20, 40, 80, and 120 m. Within each cell, we average observations per vehicle and then vehicles per model. We compute Spearman correlations for model pairs with at least six jointly observed cells and nonconstant ranks. For within-brand statistics, we average pairs within a brand and then weight brands equally. For cross-brand statistics, we average model pairs within brand pairs, then average equally over partner brands within each anchor brand and over anchor brands.

\begin{figure*}[!t]
\centering
\includegraphics[width=\textwidth]{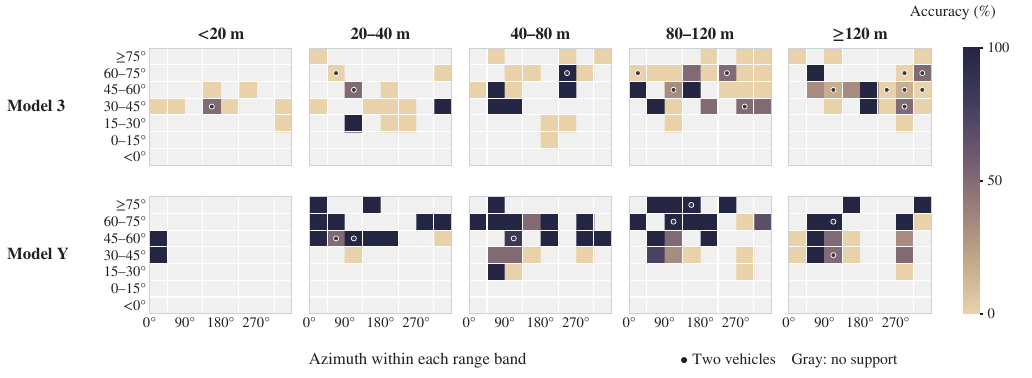}
\caption{\textbf{Single-image accuracy within range bands.} Measured cells by range for Model 3 and Model Y. Each model has two test vehicles. Cell accuracy weights supported vehicles equally. Dots mark support from both vehicles and gray marks empty cells.}
\label{fig:range-strata}
\end{figure*}

The matched cohort has 25 brands and 108 models, with 283 within-brand and 5,285 cross-brand pairs. The median number of shared cells is 39 for both groups. The average within-brand and cross-brand correlations are 0.0045 and 0.0515. Requiring two vehicles on both sides of each common cell leaves four brands and 22 models, with 13 within-brand and 32 cross-brand pairs. Their correlations are 0.1199 and $-0.1208$. Figure~\ref{fig:range-strata} illustrates the available support within separate range bands.

\subsection{Matched additional views}

The maps above show what each view can reveal on its own. To measure what a second view adds, we hold the vehicle and first image fixed. A similar second view differs in elevation by at most $7.5^\circ$ and a different one by at least $15^\circ$. The two second views belong to the same range band, differ in azimuth by at most $15^\circ$, and have a range ratio of at most 1.2. Among feasible pairs, we minimize the normalized azimuth and log-range differences using geometry alone.

We match 2,093 of the 2,190 shared starts, covering 436 vehicles and 314 models. We average first over matched starts per vehicle, then vehicles within a model, then over models. Accuracy is 51.72\% for the first image and 58.87\% or 60.17\% after adding a similar- or different-elevation view. The two additions correct 10.53\% and 11.65\% of all predictions, respectively, and turn 3.38\% and 3.20\% from correct to incorrect. The different-elevation alternative gives an average advantage of 1.30 percentage points. Of the 314 models, 69 improve, 59 decline, and 186 tie.

We draw 5,000 resamples, keeping each vehicle's matched starts together. The paired 95\% interval is [0.69, 1.90] points when resampling vehicles within fixed models and [$-0.44$, 3.05] when resampling models and vehicles.

\begin{figure*}[!t]
\centering
\includegraphics[width=\textwidth]{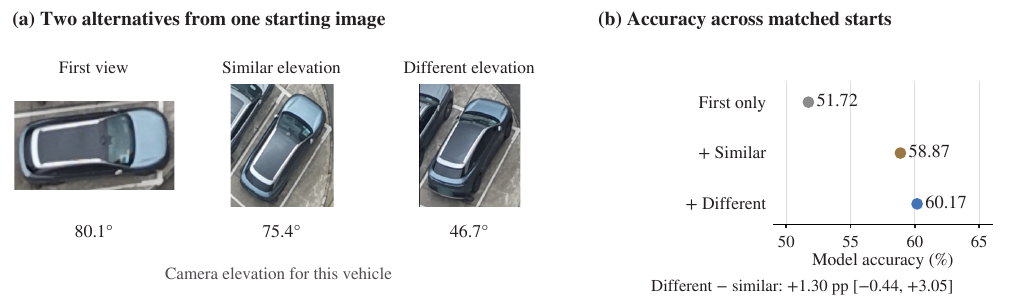}\par\vspace{1em}
\includegraphics[width=\textwidth]{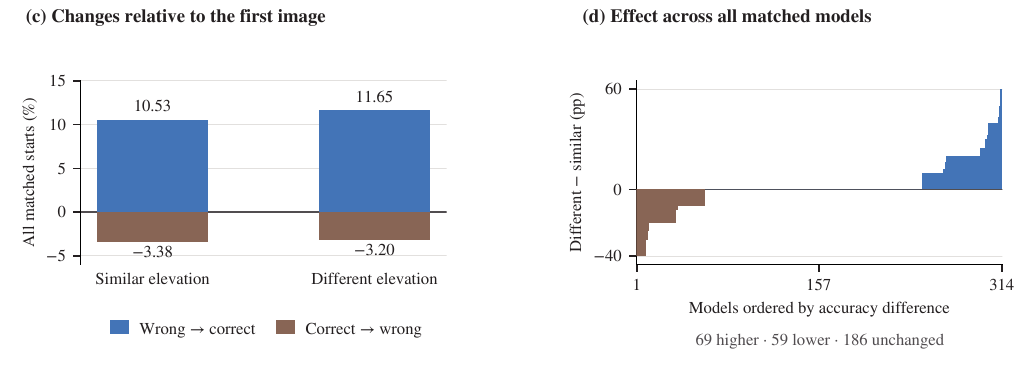}
\caption{\textbf{What a second view adds.} (a) Two additions to the same first view, matched in azimuth and range. (b) Accuracy over 2,093 matched starts; the interval shown is for the different-minus-similar accuracy difference. (c) Corrections and new errors as shares of starts. (d) Accuracy differences across the 314 matched models, including ties.}
\label{fig:matchedviews}
\label{fig:detailedspatial}
\end{figure*}

\subsection{Pairing viewing regions}

The previous comparison varies the amount of elevation change. For the maps in the main paper, we use the same deployment recognizer to replay choices among particular regions after a fixed first image. Mid elevation is $[30^\circ,60^\circ)$ and high elevation is at least $60^\circ$. When comparing these bands, we match the two additions within $15^\circ$ in azimuth and within a factor of 1.2 in range. To compare front and rear mid-elevation additions after a high start, we use positions within $60^\circ$ of the forward or backward axis and match the additions within $12^\circ$ in elevation and a factor of 1.2 in range. We choose the eligible pair with the smallest squared normalized geometry discrepancy, before reading either prediction. We average starts within a vehicle, vehicles within a model, and models equally.

For the full test set we use the common starts. The high-start elevation comparison has 660 matched starts across 334 cars and 257 models. Mid-elevation additions lead high additions by 1.12 points (paired model-and-vehicle 95\% interval $[-2.45,4.74]$). For mid-elevation starts, 1,248 matches cover 420 cars and 306 models. Mid-elevation additions lead by 3.68 points ($[0.40,6.90]$). For high starts with eligible front and rear additions, 478 matches cover 253 cars and 210 models. The front sector leads by 3.81 points ($[-0.99,8.53]$).

For Figure~\ref{fig:routes}a, we assign the 1,248 mid-start pairs to eight $45^\circ$ sectors by the circular midpoint of the candidate azimuths. Within each sector, we subtract first-view accuracy from each two-view accuracy, weighting models equally. We keep the views paired and resample models and then cars within models in 5,000 bootstrap replicates. Frusta are filled where the pointwise 95\% interval is above zero, with warmer colors showing larger mean gains. Hollow frusta mark positions outside the compared bands and cells that do not meet the coloring criterion.

For the Tesla map in Figure~\ref{fig:routes}b, we group additions by $15^\circ$ elevation bands and pool azimuth. The $30^\circ$--$45^\circ$ and $45^\circ$--$60^\circ$ bands gain 9.6 and 22.7 points on test, and 3.0 and 7.8 on validation. The shared color scale shows test gains for bands with positive means on both splits. All colored frusta within a band share the same azimuth-pooled estimate.

For Tesla we use all eligible starts on the seven vehicles in each split, covering Model 3, Model S, Model Y, and Model Y+. Model Y+ refers to the refreshed Model Y. On test cars, the matched mid-elevation advantage is 17.58 points from high starts and 10.02 from mid-elevation starts. The corresponding validation differences are 14.17 and 9.64 points. Model-and-vehicle intervals are wide on this cohort. On the test cars the two elevation comparisons favor mid-elevation additions for Model 3 and Model Y+, and high additions for Model Y. The mid-minus-high differences from high and mid starts, respectively, are $+32.7$ and $+21.8$ points for Model 3, $+43.6$ and $+34.9$ for Model Y+, and $-6.0$ and $-16.7$ for Model Y. The additions tie on Model S.

\section{Additional evaluation details}
\label{sec:evalsupp}

\paragraph{Common starts and timing.}
The common first images and random sequences use seed 20261026. We estimate travel along straight segments between reconstructed camera centers in project coordinates at 5~m/s and allow 1.2~s per capture, starting at the first viewpoint.

Let $a_j$ be the position index of the $j$-th image and $\mathbf C_{a_j}$ its camera center in project coordinates. Image $k$ becomes available at time
\begin{equation}
t_k=1.2k+\frac{1}{5}\sum_{j=2}^k\|\mathbf C_{a_j}-\mathbf C_{a_{j-1}}\|_2.
\label{eq:time}
\end{equation}
At each time threshold, we score the last available prefix of each image-budget route, up to 16 images.

\Needspace{15\baselineskip}
\paragraph{MAFR route replay.}
\label{sec:mafr-replay}
The aerial adaptation of MAFR~\cite{mafr} uses a GRU recognizer and region selector with the same frozen image features. We partition the space into eight azimuth sectors, three elevation bands split at $30^\circ$ and $60^\circ$, and three range bands from vehicle-weighted training tertiles of $\log(1+r)$. Each occupied region contributes one sampled representative, with the common starting view representing its own region. We select its weights by validation accuracy from two to 16 images. For Table~\ref{tab:multi}, we hold the resulting routes fixed and apply our shared recognizer to each prefix. We carry the last prediction forward after exhaustion; at the 16-image budget the model-averaged number of acquired views is 15.77.

\paragraph{Paired effects of brand adaptation.}
We pair predictions by vehicle, start, budget, and seed. The adapted policy changes 2.57\% of the predictions from wrong to correct and 1.68\% from correct to wrong relative to the global policy. We average over starts, vehicles within models, models, budgets, and seeds. The resulting gain is 0.89 points. Errors within the correct brand decrease from 21.11\% to 19.93\%, and cross-brand errors increase from 8.72\% to 9.01\% (Figure~\ref{fig:errors}). Across 315 models, 60 improve, 91 decline, and 164 tie. The paired 95\% interval is $[-0.20,2.15]$ points for the route average and $[0.29,3.38]$ for the 1.77-point gain at 16 views. We use 2,000 bootstrap replicates, sampling models and then vehicles within each model while retaining all paired starts and fits.

We also recompute the brand probabilities on the saved test prefixes with the deployment recognizer. The router chooses the brand with the largest sum of model probabilities. That brand is correct on 72.83\% of starts, 88.79\% of two-view prefixes, and 93.47\% of final prefixes on the routed sequences. Among decisions that acquire another image, 7.43\% use an expert for a different brand and 6.41\% fall back to the global policy.

During the first three acquisitions after the initial view, brand routing selects views above $75^\circ$ 6.50 percentage points less often than the global policy and views at $45^\circ$--$60^\circ$ 4.14 points more often. The corresponding shares among the remaining candidates differ by less than 0.1 points.

\onecolumn
\captionsetup{hypcap=false}

\begin{center}
\includegraphics[width=.90\textwidth]{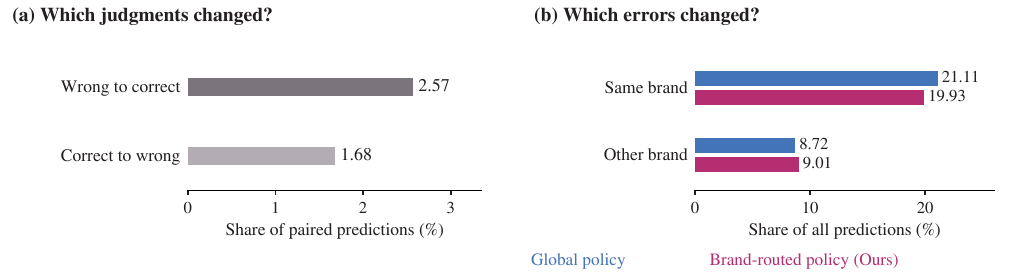}
\captionof{figure}{\textbf{How brand routing changes predictions.} (a) Corrections and new errors relative to the global policy. (b) Within-brand and cross-brand errors, as shares of all predictions.}
\label{fig:errors}
\end{center}

\section{Open-name recognition}
\label{sec:naming}

\begin{multicols}{2}
\paragraph{Image inputs.}
Each query asks for English brand and model names in JSON, based only on the images, and requests a best guess when uncertain. We apply the orientation stored in each image’s metadata before supplying the RGB crop. Each of the five common first views per test vehicle (Table~\ref{tab:single}) starts an ordered sequence for multi-image evaluation (Table~\ref{tab:multi}). Voting combines independent image responses, resolving ties lexicographically. Joint input presents the first $k$ images in sequence and requests one answer. For each vision-language model, this gives 2,190 groups per budget and 35,040 in total. We run the GPT-6.1-Sol joint queries through Codex CLI. Qwen3.5-9B uses BF16, its default processor and greedy decoding, with thinking disabled and a 96-token limit.

\paragraph{Open names.}
Open-name generation is one way to recognize categories without a supervised classifier on the target labels. Other approaches match images to prompted class names or retrieve category knowledge for fine-grained reasoning~\cite{clip,expertfg}. Prior work distinguishes the specificity of open names from their correctness~\cite{taxonomy}. Here we map each response to the evaluation labels. We parse the first JSON object, normalize case and spacing, and resolve reviewed aliases while preserving suffixes such as Plus and PHEV. Model accuracy requires a unique correct match, and brand accuracy is scored independently. Invalid or unmapped responses remain in the denominator. For each of the five starts, we average accuracy over cars within each model and then give all models equal weight. Tables~\ref{tab:single} and~\ref{tab:multi} report the mean and sample standard deviation across these five scores. For Avg., we first average budgets 1--16 within each start.

\paragraph{Paired domains.}
The comparison in Sec.~\ref{sec:domain-gap} uses the annotated whole-car boxes for CompCars and all eligible aerial views of the matched test vehicles. We ask for the target vehicle’s English brand and model as JSON. Each MLLM uses the same naming query in both domains. For each name, ground accuracy averages photos and aerial accuracy averages first within vehicles and then across vehicles. Both domains weight names equally. We resample the 91 names in pairs 10,000 times and report the 2.5th and 97.5th percentiles of the ground-to-air accuracy drop. The matched comparison uses 11,895 ground photographs and 9,454 aerial views of 135 vehicles. The model-accuracy drops are 48.50 points for Qwen and 65.64 points for GPT-6.1-Sol, with paired 95\% intervals of $[42.75,54.08]$ and $[60.55,70.38]$, respectively.
\end{multicols}

\end{document}